%% file: main.tex
\documentclass[10pt,twocolumn,letterpaper]{article}

\usepackage[pagenumbers]{cvpr} 

\input{preamble}
\definecolor{cvprblue}{rgb}{0.21,0.49,0.74}
\usepackage[pagebackref,breaklinks,colorlinks,allcolors=cvprblue]{hyperref}

\def\confName{CVPR}
\def\confYear{2027}

\title{HAViST: Heterogeneous Audio-Visual Spatial-Temporal Distillation}

\author{Yifan Li\\
Michigan State University\\
{\tt\small liyifa11@msu.edu}
\and
Zheda Mai\\
The Ohio State University\\
{\tt\small mai.145@osu.edu}
\and
Yu Kong\\
Michigan State University\\
{\tt\small yukong@msu.edu}
}

\begin{document}
\maketitle
\input{sec/0_abstract}
\input{sec/1_intro}
\input{sec/2_related_work}

\input{sec/3_method}

\input{sec/4_experiments}
\input{sec/5_limitations}
\input{sec/6_conclusion}

{
    \small
    \bibliographystyle{ieeenat_fullname}
    \bibliography{main}
}

\input{sec/5_appendix}

\end{document}

%% file: preamble.tex
\usepackage{stfloats}
\usepackage{wrapfig}
\usepackage{colortbl}

\usepackage[skins]{tcolorbox}
\usepackage{needspace}
\definecolor{costateal}{RGB}{66,133,202}
\definecolor{takebg}{RGB}{237,245,253}
\newtcolorbox{questionbox}{
  enhanced,
  colback=white,colframe=costateal,
  boxrule=0.5pt,arc=1.3pt,
  left=4pt,right=4pt,top=3pt,bottom=3pt,boxsep=0pt,
  before skip=5pt,after skip=5pt,
  fontupper=\small
}
\newtcolorbox{keytakeaway}{
  enhanced,
  colback=takebg,frame hidden,
  borderline west={1.2pt}{0pt}{costateal},
  sharp corners,
  left=5pt,right=4pt,top=3pt,bottom=3pt,boxsep=0pt,
  before skip=5pt,after skip=5pt,
  fontupper=\small
}

\newtcolorbox{appendixcontents}{
  enhanced,
  colback=takebg,colframe=costateal!30,
  boxrule=0.4pt,arc=2pt,
  left=10pt,right=10pt,top=8pt,bottom=6pt,boxsep=0pt,
  before skip=0pt,after skip=12pt,
  fontupper=\small
}
\newcommand{\appendixcontentsentry}[1]{%
  \noindent\hyperref[#1]{\hbox to \linewidth{%
    \makebox[1.8em][l]{\textcolor{costateal}{\bfseries\ref*{#1}.}}%
    \textcolor{black}{\begingroup
      \renewcommand{\texorpdfstring}[2]{##2}\nameref*{#1}%
    \endgroup}\enspace
    \textcolor{costateal!40}{\leaders\hbox{.\kern0.45em}\hfill}%
    \enspace\makebox[1.8em][r]{\textcolor{costateal}{\pageref*{#1}}}%
  }}\par\vspace{3pt}%
}

%% file: sec/0_abstract.tex
\begin{abstract}
Efficient audio-visual perception is essential for real-time multimodal understanding in resource-constrained applications. To this end, audio-visual adaptation offers a lightweight solution, yet they typically learn cross-modal interactions separately for each task.
Meanwhile, multimodal large language models (MLLMs) offer rich priors but are costly to
deploy.
We propose Heterogeneous Audio-Visual Spatial-Temporal distillation
(HAViST), which distills a frozen MLLM's spatial-temporal and semantic
knowledge into lightweight adapters and LoRA on frozen unimodal encoders.
Direct distillation is difficult because teacher and student tokens differ
in context and granularity.
We place one bottleneck adapter per encoder stage to model cross-modal
spatial interactions and temporal dependencies.
Learnable resamplers reconcile token granularity, while spatial, temporal,
and fusion losses align token features, inter-segment relations, and joint
clip representations.
After distillation, the same pretrained student is adapted with
task-specific heads, without the teacher or resamplers.
HAViST achieves 83.0\% accuracy on AVE with 3.5\% trainable parameters.
The same distilled initialization transfers to segmentation and question
answering, suggesting that MLLM priors can be reused across tasks with
different spatial and semantic demands.
\end{abstract}

%% file: sec/1_intro.tex
\section{Introduction}
\label{sec:intro}








Humans perceive the world by seeing and hearing together.
Audio-visual learning aims to give machines the same
ability~\cite{wei2022learning}.
The prevailing paradigm has been to learn audio-visual encoders with
discriminative objectives~\cite{arandjelovic2017look, akbari2021vatt, girdhar2023imagebind},
and then adapt them to each downstream task separately.
Multimodal large language models
(MLLMs)~\cite{su2023pandagpt, han2024onellm, xu2025qwen3, team2026qwen3, tang2026wave}
are now changing this paradigm: a single model can address a wide range of
audio-visual tasks~\cite{qin2026audio}.
This generality, however, comes at a cost.
MLLMs have billions of parameters, and their outputs are sentences or
clip-level embeddings, not dense spatial-temporal predictions like per-frame
masks of sounding objects.
This hinders their practical use in real-time applications, such as robot perception.

\begin{figure}
    \centering
    \includegraphics[width=0.9\linewidth]{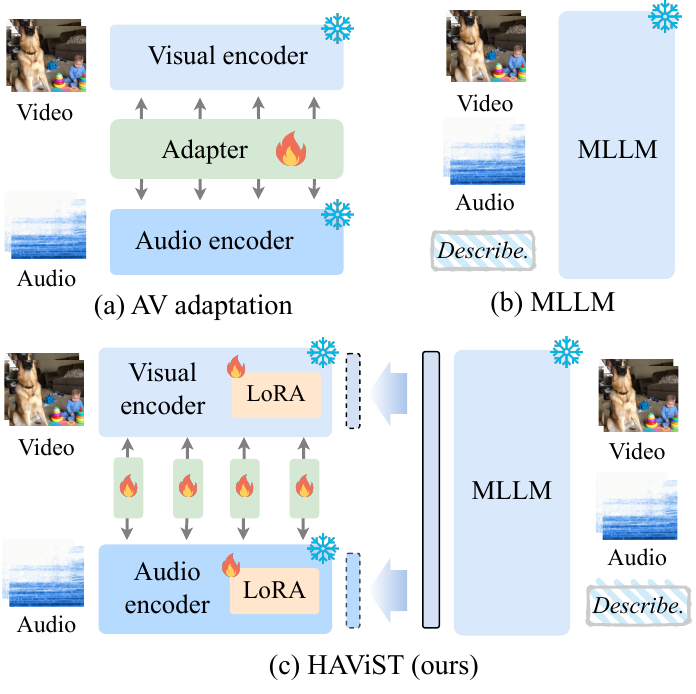}
    \caption{Comparison of AV adaptation, MLLM and HAViST.
    (a) AV adapters bridge frozen unimodal encoders and are tuned per downstream task.
    (b) MLLMs jointly model audio and video in language space.
    (c) HAViST distills a frozen MLLM's priors into stage adapters and LoRA on frozen audio-visual encoders.}
    \label{fig:motivation}
\end{figure}

Parameter-efficient audio-visual (AV) adaptation offers a lighter
alternative~\cite{lin2023vision, duan2023cross, cheng2024mixtures, zhou2025mettle}.
These methods keep pretrained encoders frozen and train small adapters between
the audio and visual streams (see Fig. \ref{fig:motivation}), \eg, latent-token bottlenecks~(LAVISH~\cite{lin2023vision}), spatial-channel-temporal attention~(DG-SCT~\cite{duan2023cross}), mixtures of adapter experts
(AVMoE~\cite{cheng2024mixtures}), and layer-wise meta-tokens
(Mettle~\cite{zhou2025mettle}).
They are cheap to train and perform well, but have three limitations.
First, most adapters are inserted into every layer, which adds considerable
inference cost.
Second, the encoders are pretrained on unimodal data, so their audio and visual
features are not aligned.
Third, the adapters are trained from scratch on each task, so they carry no
spatial-temporal or semantic prior and must be relearned for every new task.
MLLMs do not suffer from the latter two: trained on massive audio-visual data,
they produce aligned features with rich spatial-temporal and semantic knowledge.
But, as noted above, they are too costly for real-time use. Thus, we ask such a research question:

\begin{questionbox}
\textbf{Question:} \emph{Can an efficient adapter acquire aligned
audio-visual features and spatial-temporal semantic priors, without the cost of
an MLLM?}
\end{questionbox}

A straightforward solution is to distill an MLLM into the adapters.
This is nontrivial, because the teacher and the student are heterogeneous.
First, their tokens carry different context.
The teacher computes audio, visual, and text tokens jointly in one sequence,
so each token is contextualized across time and modalities.
Each student token, in contrast, comes from a single modality at a single time
step.
Second, they differ in granularity.
The teacher and the student represent each second with different numbers of
visual and audio tokens, so there is no one-to-one correspondence between
them.
As a result, the student's features cannot be matched to the teacher's
directly.

To address these problems, we propose Heterogeneous Audio-Visual
Spatial-Temporal distillation (HAViST, see Fig. \ref{fig:motivation}).
The core idea is simple: instead of learning priors from scratch on each task, we
distill them once from an MLLM into lightweight adapters on frozen encoders.
The adapters are designed to be efficient and to fuse audio-visual
features across space and time.
To keep inference cheap, we insert one adapter per stage (\ie, every few
layers), rather than at every layer.
To narrow the context gap, each stage adapter fuses the two modalities and
models temporal dependencies.
We also add LoRA~\cite{hu2022lora} to the encoders to shift their unimodal features toward the teacher's shared space.

The distillation losses target the remaining problems.
To align the two modalities, a spatial loss matches the student's audio and visual tokens to the same teacher within each second, thereby aligning them with each other while inheriting the teacher's semantics.
To transfer temporal priors, a temporal loss aligns the student's and teacher's pairwise similarities across seconds for each modality, rather than matching features directly.
This transfers how the content evolves over time, without requiring the
features to match exactly.
To transfer the teacher's joint understanding of the clip, a fusion loss aligns
a clip-level summary of both streams with the teacher's joint representation.
Furthermore, to bridge the granularity gap, a learnable resampler maps the
student's tokens onto the teacher's token layout.
The resampler is discarded after distillation, so it adds no cost downstream.

Our contributions are three-fold:
\begin{itemize}[leftmargin=*,labelsep=0.5em,nosep]
    \item We formulate heterogeneous audio-visual spatial-temporal distillation:
    transferring spatial-temporal and semantic knowledge from an MLLM to
    lightweight adapters on frozen unimodal encoders, despite differences in
    token context and granularity.
    \item We propose a stage adapter that is inserted once per stage rather than
    at every layer, and fuses the audio and visual streams spatially and
    temporally.
    \item We propose a distillation framework that bridges the heterogeneity
    between unimodal encoders and an MLLM, with spatial, temporal, and fusion
    losses and a training-only token resampler.
\end{itemize}

%% file: sec/2_related_work.tex
\section{Related Work}
\subsection{Audio Visual Pretraining}
Sound and images co-occur in video, so one can supervise the other for free.
Pretraining methods differ in how they turn this co-occurrence into a learning
signal.
\emph{Cross-modal supervision} trains one modality to predict the other, \eg,
by distilling visual networks into an audio
network~\cite{aytar2016soundnet, wu2022wav2clip}, or by using sound to
supervise vision~\cite{owens2016ambient}.
\emph{Correspondence} methods learn whether audio and video belong together,
first by classifying matched or synchronized
pairs~\cite{arandjelovic2017look, korbar2018cooperative, owens2018audio}, then
by contrasting them against many
negatives~\cite{morgado2021audio, patrick2021compositions, lin2024siamese, kim2024equiav},
possibly with text~\cite{alayrac2020self, akbari2021vatt, vyas2026pushing}, or
by cross-modal clustering~\cite{alwassel2020self}.
\emph{Masked modeling} methods predict masked audio and visual content in the
input space~\cite{georgescu2023audiovisual, huang2023mavil, gong2023contrastive},
as clusters~\cite{shi2022learning}, or in the embedding
space~\cite{teotia2026mjepa}.
\emph{Language-anchored} methods bind audio to images or text in a shared
space~\cite{guzhov2022audioclip, girdhar2023imagebind, zhu2024languagebind, chen2023vast}.
Recent MLLMs further connect audio and visual encoders to a large language
model~\cite{su2023pandagpt, han2024onellm, sun2024video, xu2025qwen3, team2026qwen3},
whose hidden states can serve as audio-visual embeddings~\cite{tang2026wave}.
All these methods train their models on large video corpora.
We instead keep the encoders frozen, and pretrain only lightweight adapters by
distilling an MLLM.
\begin{figure*}
    \centering
    \includegraphics[width=1\linewidth]{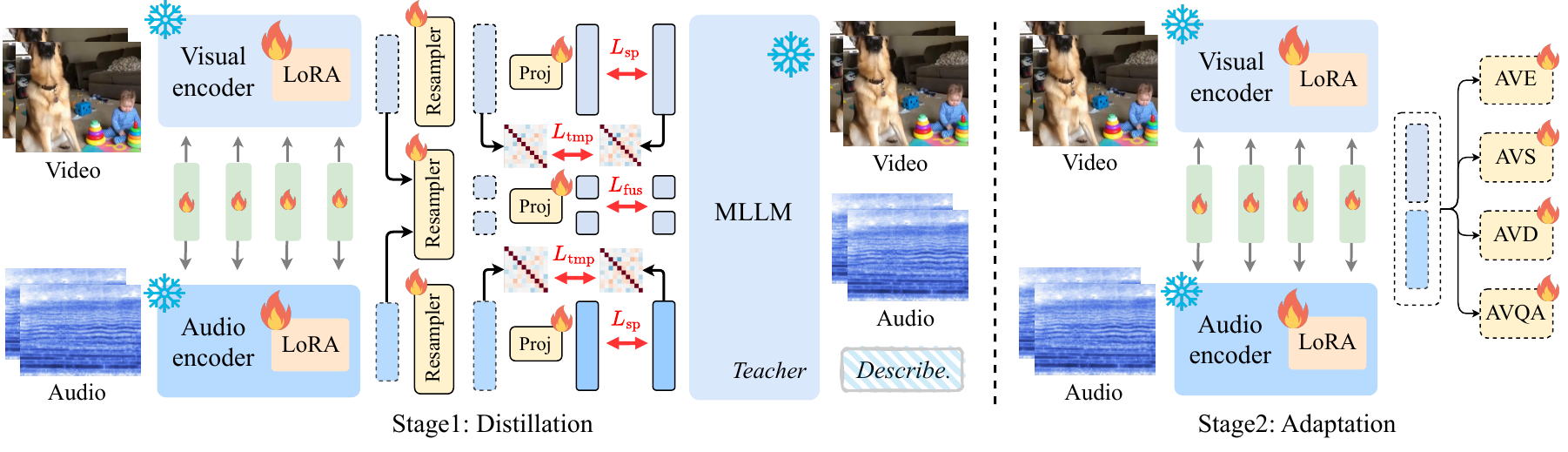}
    \caption{Overview of HAViST. In Stage~1, stage adapters model spatial and temporal interactions between frozen audio and visual encoders. Resamplers align student and teacher tokens, while spatial, temporal, and fusion losses transfer knowledge from a frozen MLLM. In Stage~2, the adapters and LoRA are tuned with task-specific heads.}
    \label{fig:havist-framework}
\end{figure*}

\subsection{Audio Visual Distillation}
Unlike the pretraining methods above, knowledge distillation learns from a
trained teacher rather than from the data, by matching its
outputs~\cite{hinton2015distilling}, features~\cite{romero2015fitnets}, or
relations~\cite{park2019relational}.
\emph{Cross-modal} distillation teaches a student with a teacher of another
modality~\cite{gupta2016cross, xue2023modality}, \eg, faces for
speech~\cite{albanie2018emotion}, speech recognizers for lip
reading~\cite{afouras2020asr, zhao2020hearing, ren2021learning}, or several
modalities for one~\cite{radevski2023multimodal, chen2021distilling}.
\emph{Spatial} distillation transfers the locations of sounding objects from
visual detectors or acoustic
images~\cite{gan2019self, valverde2021there, perez2020audio, yaghoubi2023acoustic}.
\emph{Foundation-model} distillation compresses large models into compact
students~\cite{zhang2025audio, ranzinger2024radio, zhu2026eupe}, and EUPE
finds it better to first merge the teachers into one large proxy
teacher~\cite{zhu2026eupe}.
For omni-modal LLMs, however, distillation so far stays between
LLMs~\cite{zhao2026opod, shui2026opcad, wang2025sightsound}.
Distillation is harder when teacher and student differ in
architecture~\cite{hao2023one} or feature structure~\cite{jo2026codebook}, and
when teachers differ in reliability~\cite{xu2026orthogonal}.
Our setting combines these difficulties: the teacher is an MLLM that processes
audio and video jointly, while the student is a pair of unimodal encoders.

\subsection{Audio Visual Adaptation}
Parameter-efficient transfer learning~\cite{he2022towards, yu2024visual}
trains a few extra parameters on a
frozen model, \eg, adapters~\cite{houlsby2019parameter},
prompts~\cite{jia2022visual}, or LoRA~\cite{hu2022lora}.
Audio-visual adaptation applies it to frozen unimodal encoders, and existing
methods fall into three groups.
\emph{In-backbone} methods insert
adapters~\cite{lin2023vision, radman2024avpea, wang2024stgcma, mahmud2024maavt, liu2023lstta},
adapter experts~\cite{cheng2024mixtures},
prompts~\cite{duan2023cross, zhao2024copl},
or low-rank updates~\cite{suharitdamrong2026cola} into every layer to exchange
cross-modal information.
\emph{Side} methods leave the backbone intact and learn a parallel branch of
compact tokens~\cite{zhou2025mettle, rho2025molt}, which reduces training
memory.
\emph{Knowledge-augmented} methods add information beyond task labels, such as
text~\cite{kim2026tb} or knowledge shared across tasks~\cite{xuan2026task}.
Our work belongs to the last group, but distills an MLLM into the adapters
once.

%% file: sec/3_method.tex
\section{Method}

\noindent\textbf{Problem formulation.}
HAViST distills a frozen MLLM into audio-visual encoders with stage adapters
and LoRA, then transfers the student to downstream tasks
(Fig.~\ref{fig:havist-framework}).
We freeze the pretrained encoder weights and train the adapters, LoRA, and
distillation components.
Each video has $T$ segments, each containing one frame and aligned audio.
For modality $m\in\{a,v\}$ at time $t$,
$X_t^m\in\mathbb{R}^{N_m\times d_m}$ and
$Y_t^m\in\mathbb{R}^{M_m\times D}$ denote student and teacher tokens.
The teacher processes audio and video in a joint sequence, whereas the
pretrained student encoders process each modality and segment separately.
Stage adapters model spatial and temporal interactions between modalities.
Resamplers and distillation losses align the heterogeneous teacher and student.

\subsection{Stage Adapter}
\begin{figure}
    \centering
    \includegraphics[width=0.8\linewidth]{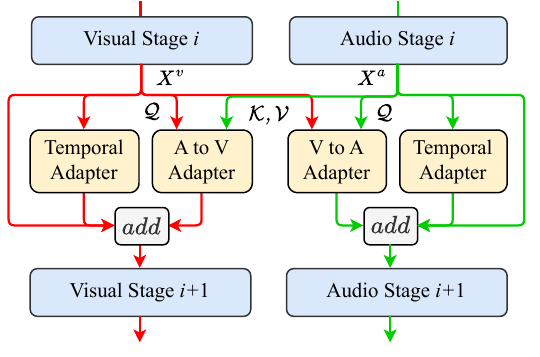}
    \caption{Stage adapter architecture. Stage adapter includes two components: cross-modal spatial adapter and temporal adapter for learning cross-model spatial and temporal information.}
    \label{fig:stage-adapter}
\end{figure}

Cross-modal cues should inform feature extraction at multiple depths.
We insert one adapter per encoder stage (Fig.~\ref{fig:stage-adapter}),
with parallel branches for cross-modal spatial interaction and temporal
modeling.
This requires fewer fusion operations than layer-wise
adapters~\cite{lin2023vision, duan2023cross, cheng2024mixtures, zhou2025mettle}.

\noindent\textbf{Cross-modal spatial interaction.}
To connect sounds with visual content within a segment, we use
bidirectional multi-head attention (MHA).
Omitting batch, stage, and time indices, we compute
\begin{equation}
    H^m = \operatorname{MHA}\bigl(
    \mathcal{Q}_{m,\theta}(X^m), \mathcal{K}_{m,\theta}(X^{\bar m}), \mathcal{V}_{m,\theta}(X^{\bar m})\bigr),
\end{equation}
where $\bar m$ is the other modality.
The projections $\mathcal{Q}_{m,\theta}$, $\mathcal{K}_{m,\theta}$, and
$\mathcal{V}_{m,\theta}$ apply layer normalization (LN) and map features to
width $d_{\mathrm{sp}}$, giving $H^m\in\mathbb{R}^{N_m\times d_{\mathrm{sp}}}$.
A feed-forward network (FFN) refines the result before up-projection:
\begin{equation}
    \widetilde H^m
    = X^m + g_m \mathcal{U}_{m,\theta}\bigl(H^m + \operatorname{FFN}(H^m)\bigr),
\end{equation}
Here, $\mathcal{U}_{m,\theta}$ restores $d_m$ channels, so
$\widetilde H^m\in\mathbb{R}^{N_m\times d_m}$.

\noindent\textbf{Temporal interaction.}
To model events across segments efficiently, we use a bottleneck temporal
branch (Fig.~\ref{fig:temporal-adapter}).
We pool spatial tokens within each segment and project the result to a smaller dimension
$d_{\mathrm{tmp}}$. Temporal modeling then operates on only $T$ compact
features:
\begin{equation}
    z_t^m = \mathcal{D}_{m,\theta}^{\mathrm{temp}}\!\left(
    \operatorname{LN}\!\left(\frac{1}{N_m}\sum_{i=1}^{N_m}X_{t,i}^m\right)
    \right).
\end{equation}
Stacking $z_t^m$ gives $Z^m\in\mathbb{R}^{T\times d_{\mathrm{tmp}}}$.
The temporal network $\mathcal{T}_{m,\theta}$ applies a BiLSTM, temporal
self-attention, and an FFN, each with a residual connection.
We use RoPE~\cite{su2021roformer} on the attention queries and keys.
The output is up-projected and broadcast to every token at the same time
step. The full adapter output is
\begin{equation}
    X_{t,i}^{m,\mathrm{out}} = \widetilde H_{t,i}^m
    + h_m \mathcal{U}_{m,\theta}^{\mathrm{temp}}\bigl(\mathcal{T}_{m,\theta}(Z^m)_t\bigr),
\end{equation}
\begingroup
\setlength{\intextsep}{6pt}
\setlength{\columnsep}{10pt}
\begin{wrapfigure}{r}{0.5\columnwidth}
    \centering
    \includegraphics[width=\linewidth]{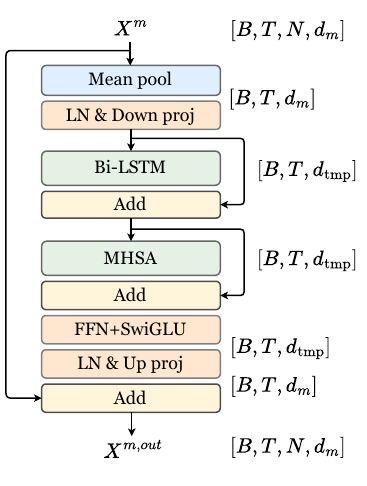}\vspace{-10pt}
    \caption{Bottleneck temporal branch. BiLSTM and MHSA learn temporal
    context from pooled, low-dimensional features to enrich spatial tokens.}
    \label{fig:temporal-adapter}
\end{wrapfigure}
where $\mathcal{U}_{m,\theta}^{\mathrm{temp}}$ maps $d_{\mathrm{tmp}}$ to
$d_m$.
Both branches take $X^m$ as input; their gates $g_m,h_m\in\mathbb{R}$ are
learnable scalars initialized to zero.
The output has shape $T\times N_m\times d_m$.

\noindent\textbf{Encoder alignment with LoRA.}
Stage adapters exchange features at stage boundaries.
We use modality-specific LoRA~\cite{hu2022lora} updates to each encoder's
query, key, and value projections to also adapt its internal transformations
to the teacher's feature space.
\par
\endgroup

\subsection{HAViST Distillation}
\noindent\textbf{Overall objective.}
We distill the last-layer features of WAVE-7B~\cite{tang2026wave}, which
processes each 10-second audio-visual clip jointly.
To transfer local semantics, temporal relationships, and global audio-visual
meaning, we optimize
\begin{equation}
    \mathcal{L}_{\mathrm{distill}}
    = \mathcal{L}_{\mathrm{sp}}
    + 0.5\,\mathcal{L}_{\mathrm{tmp}}
    + \mathcal{L}_{\mathrm{fus}}.
\end{equation}

\noindent\textbf{Token alignment.}
To preserve token-level supervision across different token counts, prior works such as RADIO~\cite{ranzinger2024radio} and EUPE~\cite{zhu2026eupe} align token sequences via interpolation. However, interpolation assumes strict spatial correspondence across tokens, which does not hold for heterogeneous architectures. Therefore, we introduce a content-aware resampler that dynamically aligns the token representations via cross-attention.
The comparison in Fig.~\ref{fig:design-ablation} supports learned resampling
over linear interpolation on both AVE and AVS.

A modality-specific resampler $\mathcal{R}_{m,\theta}$ uses $M_m$ learned
queries to aggregate each segment's final normalized student tokens in
$d_m$ channels.
A linear projection $\mathcal{P}_{m,\theta}$ maps the result to $D$ channels:
\begin{equation}
    \widehat X_t^m
    = \mathcal{P}_{m,\theta}\!\left(
        \mathcal{R}_{m,\theta}\bigl(X_t^{m,\mathrm{out}}\bigr)\right)
    \in \mathbb{R}^{M_m\times D}.
\end{equation}
The resampler has one cross-attention block with an FFN and residual
connections; its parameters are shared across time.
Here, $X_t^{m,\mathrm{out}}$ denotes the final encoder output, and
$M_a=25$, $M_v=64$, $D=3584$.

\noindent\textbf{Spatial loss.}
We supervise individual tokens to retain spatial details within each
segment.
For token vectors $x,y\in\mathbb{R}^{D}$, we use mean squared error (MSE)
plus cosine distance:
\begin{equation}
    \ell_{\mathrm{align}}(x,y)
    = \frac{\|x-y\|_2^2}{D}
    + \frac{1}{2}\bigl[1-\operatorname{cos}(x,y)\bigr].
\end{equation}
We match aligned student and teacher tokens within each segment:
\begin{equation}
    \mathcal{L}_{\mathrm{sp}}
    = \frac{1}{2T}\sum_{m\in\{a,v\}}\sum_{t=1}^{T}
    \frac{1}{M_m}\sum_{i=1}^{M_m}
    \ell_{\mathrm{align}}\bigl(\widehat X_{t,i}^m,Y_{t,i}^m\bigr).
\end{equation}

\noindent\textbf{Temporal loss.}
To transfer temporal structure beyond local feature matching, we compare
relations between segments in each model's native feature space.
The student tokens are pooled before resampling and projection:
\begin{equation}
    s_t^m = \frac{1}{N_m}\sum_{i=1}^{N_m}X_{t,i}^{m,\mathrm{out}},
    \quad
    u_t^m = \frac{1}{M_m}\sum_{i=1}^{M_m}Y_{t,i}^m.
\end{equation}
For $t'\ne t$, the student relation distribution is
\begin{equation}
    P_{tt'}^{m,\mathrm{S}}
    = \frac{\exp\bigl(\operatorname{cos}(s_t^m,s_{t'}^m)/\tau\bigr)}
    {\sum_{k\ne t}\exp\bigl(\operatorname{cos}(s_t^m,s_k^m)/\tau\bigr)},
\end{equation}
with $\tau=0.05$ and $P_{tt}^{m,\mathrm{S}}=0$.
The teacher distribution $P^{m,\mathrm{T}}$ is computed identically from
$u_t^m$, also masking the diagonal.
We match the distributions with row-wise KL divergence:
\begin{equation}
    \mathcal{L}_{\mathrm{tmp}}
    = \frac{1}{2T}\sum_{m\in\{a,v\}}\sum_{t=1}^{T}
    D_{\mathrm{KL}}\!\left(
        P_{t,:}^{m,\mathrm{T}}\,\|\,P_{t,:}^{m,\mathrm{S}}
    \right).
\end{equation}
\input{tables/avs_comparison}

\noindent\textbf{Fusion loss.}
To supervise the joint meaning of the clip, we use two teacher readouts that
follow the audio-visual input.
The teacher targets $f_{\mathrm{end}}^{\mathrm{T}},
f_{\mathrm{last}}^{\mathrm{T}}\in\mathbb{R}^{D}$ are its last-layer hidden
states at the final end-of-message token and final input position.
The student projects both modalities to $d_{\mathrm{fus}}=512$ channels and
adds learned modality embeddings.
A fusion resampler $\mathcal{F}_{\theta}$ uses two learned queries to attend
to all $T(N_a+N_v)$ tokens, followed by an FFN with residual connections:
\begin{equation}
    \begin{aligned}
        Z_{\mathrm{fus}} &= \mathcal{F}_{\theta}\bigl(
            X^{a,\mathrm{out}},X^{v,\mathrm{out}}\bigr), \, 
        f_r^{\mathrm{S}} &= \mathcal{P}_{r,\theta}^{\mathrm{fus}}\bigl(
            (Z_{\mathrm{fus}})_r\bigr).
    \end{aligned}
\end{equation}
Here, $Z_{\mathrm{fus}}\in\mathbb{R}^{2\times d_{\mathrm{fus}}}$ and
$r\in\{\mathrm{end},\mathrm{last}\}$ indexes the query outputs.
Each query has its own projection to $D$ channels, allowing it to learn a
dedicated summary for its teacher readout:
\begin{equation}
    \mathcal{L}_{\mathrm{fus}}
    = \frac{1}{2}\sum_{r\in\{\mathrm{end},\mathrm{last}\}}
    \ell_{\mathrm{align}}\bigl(f_r^{\mathrm{S}},f_r^{\mathrm{T}}\bigr).
\end{equation}
The resamplers are discarded after distillation; downstream heads use the
student's native features.

%% file: tables/avs_comparison.tex
\begin{table*}[t]
    \centering
    \caption{Accuracy and efficiency on AVSBench S4 and MS3.
    $\dagger$ marks literature
    full-model parameter statistics and accuracies,
    except Mettle accuracy ($\ddagger$),
    which is from our reproduction. $\ast$ marks reproduced baseline costs on one A6000 GPU with batch size of 1.
    Both stage-adapter variants include an extra LoRA. Best and second-best results are \textbf{bolded} and \underline{underlined}.}
    \label{tab:avs-comparison}
    \footnotesize
    \setlength{\tabcolsep}{3pt}
    \renewcommand{\arraystretch}{1.10}
    \resizebox{0.96\textwidth}{!}{%
    \begin{tabular}{@{}lcccccccc@{}}
        \toprule
        & \multicolumn{2}{c}{Backbone + adapters}
        & \multicolumn{2}{c}{Full model}
        & \multicolumn{3}{c}{Backbone + adapter GPU costs} & mIoU (\%) \\
        \cmidrule(lr){2-3} \cmidrule(lr){4-5} \cmidrule(lr){6-8}
        Method & \shortstack{Total\\(M)} & \shortstack{Adapter\\trainable (\%)}
        & \shortstack{Total\\(M)} & \shortstack{Trainable\\(\%)}
        & \shortstack{Training proxy\\memory (GB)} & \shortstack{Inference\\memory (GB)}
        & \shortstack{Inference\\latency (ms)} & \\
        \midrule
        \multicolumn{9}{l}{\textbf{AVSBench-S4 (single source)}} \\
        \midrule
        LAVisH$^{\dagger}$~\cite{lin2023vision}
        & 362.2 & 28.2 & 508.4 & 55.0 & 5.8$^{\ast}$ & 1.7$^{\ast}$ & 95.7$^{\ast}$ &  78.0 \\
        DG-SCT$^{\dagger}$~\cite{duan2023cross}
        & 448.6 & 42.0 & 594.8 & 61.5 & 6.7$^{\ast}$ & 2.0$^{\ast}$ & 100.5$^{\ast}$ &  80.9 \\
        AVMoE$^{\dagger}$~\cite{cheng2024mixtures}
        & 459.8 & 43.4 & 606.0 & 62.2 & 8.9$^{\ast}$ & 2.1$^{\ast}$ & 142.6$^{\ast}$ &  \underline{81.1} \\
        Mettle$^{\ddagger}$~\cite{zhou2025mettle}
        & 264.1 & 1.5 & 327.6 & 20.6 & 1.3$^{\ast}$ & 1.3$^{\ast}$ & 57.6$^{\ast}$ &  80.5 \\
        \midrule
        \rowcolor{takebg}
        Stage adapter w/o HAViST
        & 268.6 & 3.2 & 332.3 & 21.7 & 3.8 & 1.3 & 89.4 &  79.6 \\
        \rowcolor{takebg}
        Stage adapter w/ HAViST
        & 268.6 & 3.2 & 332.3 & 21.7 & 3.8 & 1.3 & 89.4 &  \textbf{82.3} \\
        \midrule
        \multicolumn{9}{l}{\textbf{AVSBench-MS3 (multiple sources)}} \\
        \midrule
        LAVisH$^{\dagger}$~\cite{lin2023vision}
        & 370.3 & 29.8 & 516.5 & 49.6 & 5.3$^{\ast}$ & 1.7$^{\ast}$ & 98.6$^{\ast}$ &  49.1 \\
        DG-SCT$^{\dagger}$~\cite{duan2023cross}
        & 456.7 & 43.0 & 602.9 & 56.9 & 7.1$^{\ast}$ & 2.1$^{\ast}$ & 118.8$^{\ast}$ &  53.5 \\
        AVMoE$^{\dagger}$~\cite{cheng2024mixtures}
        & 371.2 & 29.9 & 517.4 & 49.7 & 7.7$^{\ast}$ & 1.7$^{\ast}$ & 152.1$^{\ast}$ &  54.5 \\
        Mettle$^{\ddagger}$~\cite{zhou2025mettle}
        & 270.6 & 3.9 & 291.7 & 21.6 & 1.6$^{\ast}$ & 1.4$^{\ast}$ & 64.6$^{\ast}$ &  \underline{56.0} \\
        \midrule
        \rowcolor{takebg}
        Stage adapter w/o HAViST
        & 268.6 & 3.2 & 332.3 & 21.7 & 3.8 & 1.3 & 89.4 &  48.4 \\
        \rowcolor{takebg}
        Stage adapter w/ HAViST
        & 268.6 & 3.2 & 332.3 & 21.7 & 3.8 & 1.3 & 89.4 &  \textbf{64.3} \\
        \bottomrule
    \end{tabular}%
    }
\end{table*}

%% file: sec/4_experiments.tex
\section{Experiments}

\subsection{Comparison with other AV-Adapters}

\noindent\textbf{Settings.}
We evaluate HAViST on audio-visual segmentation
(AVSBench~\cite{zhou2022avs}), audio-visual event localization~(AVE~\cite{tian2018audio}), and audio-visual question answering~(MUSIC-AVQA~\cite{li2022learning}), using the standard dataset splits.
For AVSBench, we evaluate on S4 and MS3, which provide one and five
annotated training frames per clip, respectively.
We report mean intersection-over-union (mIoU).
For AVE, we use the fully supervised setting and report classification
accuracy over one-second segments.
For MUSIC-AVQA, we report answer accuracy for audio, visual, and audio-visual
questions, as well as overall accuracy across all questions.
We report results to one decimal place and compute differences before rounding.

\noindent\textbf{Implementation details.}
The student uses HTS-AT~\cite{chen2022htsat} and
Swin-V2-L~\cite{liu2022swinv2} as its audio and visual encoders.
We distill WAVE-7B~\cite{tang2026wave} on the VGGSound training
split~\cite{chen2020vggsound}.
Each pretraining clip contains ten $224\times224$ frames and ten seconds of
audio sampled at 32\,kHz.
Each one-second audio chunk is repeated to match the audio encoder's
ten-second input length.
We use LoRA rank 16 and adapter bottleneck width 128.
Pretraining uses AdamW for ten epochs with eight clips per GPU.
The learning rates are $2\times10^{-4}$ for LoRA and $5\times10^{-4}$ for
newly introduced modules, with weight decay 0 and 0.05, respectively.
We use a cosine learning-rate schedule with 200 warm-up steps.

\noindent\textbf{Downstream adaptation.}
We initialize LoRA and stage adapters from distillation and fine-tune them
with a task-specific head on each benchmark.
The pretrained backbone weights remain frozen.
The teacher and resamplers are used only during pretraining; downstream
heads consume the student's native features.

\input{tables/ave_comparison}

\input{tables/avqa_comparison}

\noindent\textbf{AVS results.}
AVS highlights the value of spatial cross-modal correspondence (Tab.~\ref{tab:avs-comparison}). HAViST reaches 82.3\% and 64.3\% mIoU on S4 and MS3, outperforming the previous SOTA baseline Mettle by 1.8\% and 8.3\%, respectively. The larger MS3 gap suggests that the transferred spatial prior is especially useful when multiple sounding objects must be distinguished. Compared with layer-wise baselines, our stage adapter also improves training and inference efficiency by restricting cross-modal interaction to stage boundaries.

We further ablate the effect of HAViST initialization on the stage adapters and LoRA. The substantial gain, especially on MS3 (+15.9\% mIoU), demonstrates the effectiveness of HAViST distillation over training from scratch.

\noindent\textbf{AVE results.}
At the same deployed capacity, HAViST reaches 83.0\% accuracy after
HAViST distillation, 8.5 points above the one without distillation
(Tab.~\ref{tab:ave-comparison}). This further highlights the value of the learned
initialization. 

Notably, HAViST tunes only 3.2\% adapter parameters~(stage adapters and LoRA), which is far fewer than competing baselines (22.9\%--42.0\%), yet achieves the best accuracy among all AV-adapters. This indicates that \textit{HAViST distillation effectively transfers spatial-temporal priors from the MLLM into lightweight adapters}.

\noindent\textbf{AVQA results.}
HAViST reaches 75.3\% overall accuracy, with 82.3\% on visual questions
and 71.9\% on joint audio-visual questions (Tab.~\ref{tab:avqa-comparison}).
Notably, prior baselines rely on an extra audio-visual grounding stage \cite{li2022learning} before downstream adaptation to align sounds with visual regions. Because HAViST already distills this cross-modal alignment and semantic priors during pretraining, it matches or approaches the strongest AV-adapter baselines without this extra grounding stage.

\begin{keytakeaway}
\textbf{Takeaway:} A single HAViST-distilled initialization consistently boosts AVS, AVE, and AVQA at the same deployed cost (3.2\% trainable adapter parameters), yielding pronounced gains on multi-source segmentation and competitive AVQA accuracy without an extra grounding stage.
\end{keytakeaway}

\subsection{Ablation Study}

We examine which teacher information transfers, where it should enter
the student, and how much adaptation is needed downstream.
These are recorded single-run comparisons; protocols are detailed in
App.~\ref{app:ablations}.

\begin{figure}[t]
    \centering
    \includegraphics[width=\linewidth]{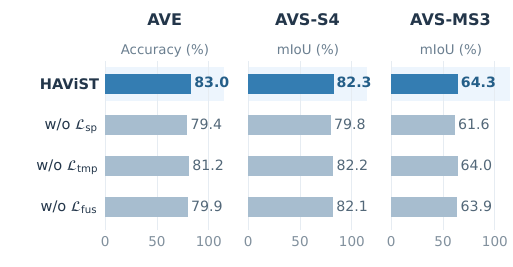}
    \caption{\textbf{Distillation objective ablations.}
    Recorded single-run AVE accuracy and AVS mIoU (\%).
    Spatial supervision has the largest ablation gap on all three tasks.}
    \label{fig:distillation-ablation}
\end{figure}

\noindent\textbf{Distillation objectives.}
The losses have task-dependent effects (Fig.~\ref{fig:distillation-ablation}).
Removing spatial supervision
produces the largest objective-ablation gap on both AVE (3.6 points)
and MS3 (2.8 points), linking local teacher structure to both event
classification and mask prediction.
Fusion supervision has a larger observed effect on AVE (3.1 points)
than MS3 (0.4 points); temporal relation supervision shows a similar
pattern (1.8 versus 0.4 points).

\begin{figure}[t]
    \centering
    \includegraphics[width=\linewidth]{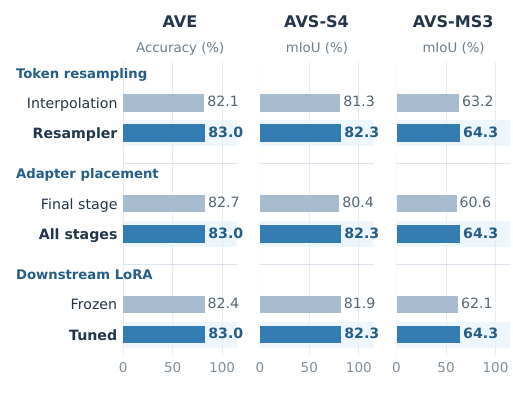}\vspace{-4pt}
    \caption{\textbf{Design comparisons.} AVE accuracy and AVS mIoU~(\%).
    Dark blue highlights the selected designs.
    Tuned LoRA reuses the original HAViST results.}
    \label{fig:design-ablation}
\end{figure}

\noindent\textbf{Impact of the resampler.}
Learned resampling consistently outperforms linear interpolation across AVE, S4, and MS3 (Fig.~\ref{fig:design-ablation}). This indicates that learned token matching is better suited for bridging heterogeneous architectures. We attribute this to the fact that linear interpolation enforces a rigid, uniform grid mapping, whereas the resampler adaptively aggregates tokens across mismatched receptive fields and semantic granularities. 

\noindent\textbf{Adapter placement.}
Fig.~\ref{fig:design-ablation} shows using only the final stage hurts more on AVS tasks. Late interaction retains most of the
event-classification performance, whereas mask prediction benefits from
exchange at intermediate resolutions.

\begin{figure}[t]
    \centering
    \includegraphics[width=\linewidth,trim=0bp 18bp 0bp 8bp,clip]{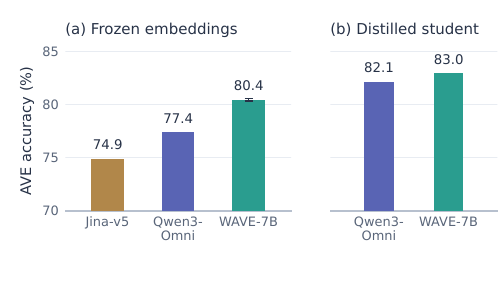}\vspace{-4pt}
    \caption{\textbf{Teacher selection.}
    Recorded AVE results with (a) frozen last-layer features and
    (b) distilled students using each teacher's recorded recipe.
    Protocols are detailed in App.~\ref{app:ablations}.}
    \label{fig:teacher-choice}
    \vspace{-4pt}
\end{figure}

\begin{figure}[t]
    \centering
    \includegraphics[width=\linewidth]{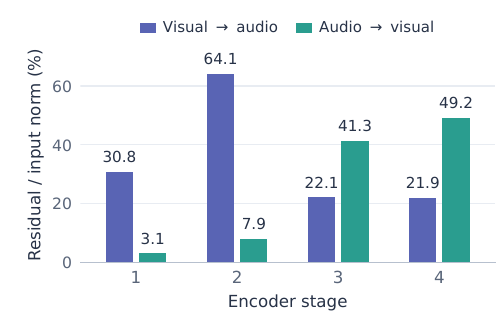}\vspace{-4pt}
    \caption{\textbf{Cross-modal update strength by stage.}
    Visual-to-audio updates peak at stage~2, while audio-to-visual updates
    increase toward later stages.}
    \label{fig:stage-av-residual}
\end{figure}

\begin{figure}[!t]
    \centering
    \includegraphics[width=\linewidth]{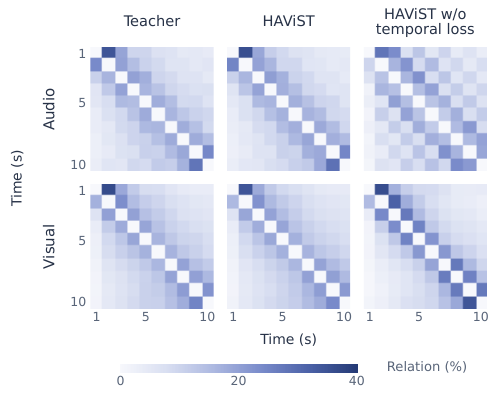}\vspace{-5pt}
    \caption{\textbf{Temporal relation distillation.}
    Mean relation maps over 100 VGGSound test clips.
    Rows show audio (top) and visual~(bottom) features.}
    \label{fig:temporal-relations}
\end{figure}

\begin{figure*}[!t]
    \centering
    \includegraphics[width=\linewidth,trim=0bp 15bp 0bp 0bp,clip]{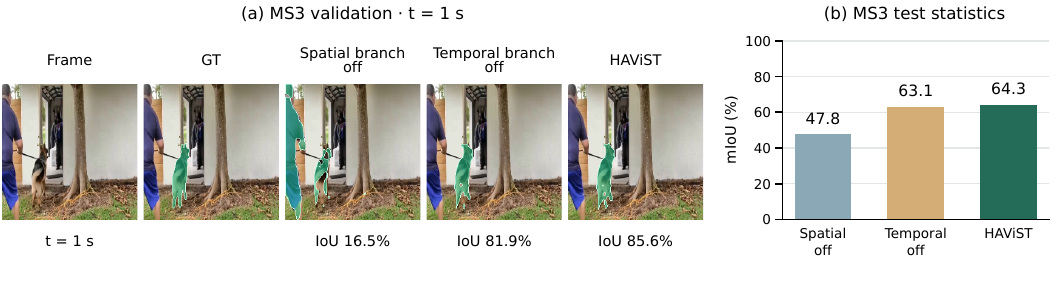}
    \caption{\textbf{Spatial and temporal branch contributions.}
    (a) An MS3 validation frame at $t=1$\,s, with per-frame IoU below each
    prediction. Green mask denotes foreground in the ground truth or prediction.
    (b) MS3 test mIoU over 64 clips (320 frames).
    Both panels use the same checkpoint; spatial or temporal adapter
    residuals are disabled independently while the AVS decoder is unchanged.}
    \label{fig:avs-branch-comparison}
    \vspace{-4pt}
\end{figure*}

\noindent\textbf{Downstream LoRA tuning.}
As shown in Fig.~\ref{fig:design-ablation}, freezing the distilled LoRA retains most of the downstream performance, while fine-tuning it yields further gains of 0.6\% on AVE and 0.4\%/2.2\% mIoU on S4/MS3. This indicates that the distilled encoder alignment is largely reusable out of the box, though complex tasks like multi-source segmentation still benefit from task-specific refinement. We therefore fine-tune LoRA during downstream adaptation by default.

\noindent\textbf{Teacher selection.} We compares several MLLM teacher (Jina-v5 \cite{akram2026jina}, Qwen3-Omni\cite{team2026qwen3}, WAVE\cite{tang2026wave}) in Fig.~\ref{fig:teacher-choice}~(a). Results show that
WAVE's last-layer features support competitive frozen-readout
performance, and its HAViST recipe reaches
83.0\% AVE accuracy versus 82.1\% for the recorded Qwen3-Omni~\cite{xu2025qwen3} recipe
(Fig.~\ref{fig:teacher-choice}~(b)).
These results support using WAVE's last layer as a practical supervision
source. 

\begin{keytakeaway}
\textbf{Takeaway:} Spatial supervision and multi-stage interaction drive dense segmentation, while temporal and fusion losses further aid event localization. Learned resampling aligns heterogeneous tokens without deployment cost, and the distilled LoRA transfers effectively even when frozen.
\end{keytakeaway}

\subsection{Analysis}

\noindent\textbf{Stage-wise cross-modal updates.}
As shown in Fig.~\ref{fig:stage-av-residual}, the two directions of cross-modal exchange exhibit distinct depth profiles: visual-to-audio updates peak early at stage~2 (64.1\%), whereas audio-to-visual updates grow progressively from 3.1\% at stage~1 to 49.2\% at stage~4. This asymmetry indicates that each modality benefits from cross-modal cues at different hierarchical depths, corroborating the MS3 placement ablation in Fig.~\ref{fig:design-ablation} in favor of multi-stage interaction over a single late fusion point.

\noindent\textbf{Temporal relation distillation.} As shown in Fig.~\ref{fig:temporal-relations}, temporal layers alone fail to recover the teacher's relational structure. Even with the same BiLSTM and temporal self-attention, removing the temporal loss causes the student to underemphasize adjacent segments in audio while overemphasizing them in vision. Adding temporal relation supervision corrects both biases, reducing the mean relation KL divergence from 0.4 to 0.1 for audio and from 0.3 to 0.1 for vision, and demonstrates how explicit teacher relations calibrate temporal continuity across modalities (App.~\ref{app:temporal-relations}).


\noindent\textbf{Branch contributions.} The spatial and temporal branches address distinct segmentation errors (Fig.~\ref{fig:avs-branch-comparison}, App.~\ref{app:avs-branches}). On MS3 (Fig.~\ref{fig:avs-branch-comparison} (b)), enabling the spatial branch boosts test mIoU by 16.5 points (from 47.8\% to 64.3\%), raising foreground recall from 64.3\% to 71.4\% while cutting background false positives from 8.0\% to 2.9\%. Improving both metrics confirms genuine foreground discrimination rather than merely predicting larger masks; visually, disabling spatial exchange both misses parts of the barking dog and spills false predictions onto the silent person nearby (Fig.~\ref{fig:avs-branch-comparison} (a)). Meanwhile, the temporal branch adds a further 1.2 mIoU points on top of the active temporal decoder, lowering false positives from 3.6\% to 2.9\% with a minor 1.2-point recall trade-off to yield more selective masks.

\noindent\textbf{Generality across backbones.} Experiments with EUPE/HTS-AT and SigLIP2/BEATs demonstrate that HAViST generalizes effectively to alternative encoder pairs~(App.~\ref{app:backbones}). For instance, EUPE/HTS-AT reaches 82.3\% and 65.1\% mIoU on S4 and MS3, confirming strong segmentation transfer with a different visual representation. Note that because these backbones differ in pretraining budgets, stage placement, and tuning policies, these results serve to validate architectural compatibility rather than a controlled encoder ranking.

\begin{keytakeaway}
\textbf{Takeaway:} Bidirectional updates peak at different depths, while relation distillation calibrates cross-modal temporal continuity. Spatial exchange drives foreground recovery and background rejection, temporal context refines mask selectivity, and the recipe transfers across diverse backbones.
\end{keytakeaway}

%% file: tables/ave_comparison.tex
\begin{table*}[t]
    \centering
    \caption{Accuracy and efficiency comparison on AVE.
    $\dagger$ marks literature full-model
    parameter statistics and accuracies,
    except Mettle accuracy ($\ddagger$),
    which is from our reproduction. $\ast$ marks reproduced baseline costs on one A6000 GPU with batch size of 1.
    Both stage-adapter variants include an extra LoRA. Best and second-best results are \textbf{bolded} and \underline{underlined}.}
    \label{tab:ave-comparison}
    \footnotesize
    \setlength{\tabcolsep}{3pt}
    \renewcommand{\arraystretch}{1.10}
    \resizebox{0.97\textwidth}{!}{%
    \begin{tabular}{@{}lcccccccc@{}}
        \toprule
        & \multicolumn{2}{c}{Backbone + adapters}
        & \multicolumn{2}{c}{Full model}
        & \multicolumn{3}{c}{Backbone + adapter GPU costs} & Acc. (\%) \\
        \cmidrule(lr){2-3} \cmidrule(lr){4-5} \cmidrule(lr){6-8}
        Method & \shortstack{Total\\(M)} & \shortstack{Adapter\\trainable (\%)}
        & \shortstack{Total\\(M)} & \shortstack{Trainable\\(\%)}
        & \shortstack{Training proxy\\memory (GB)} & \shortstack{Inference\\memory (GB)}
        & \shortstack{Inference\\latency (ms)} & \\
        \midrule
        LAVisH$^{\dagger}$~\cite{lin2023vision}
        & 362.3 & 28.2 & 374.9 & 30.6 & 8.3$^{\ast}$ & 1.9$^{\ast}$ & 158.1$^{\ast}$ &  78.6 \\
        DG-SCT$^{\dagger}$~\cite{duan2023cross}
        & 448.7 & 42.0 & 461.3 & 43.6 & 11.0$^{\ast}$ & 2.2$^{\ast}$ & 185.8$^{\ast}$ &  82.2 \\
        AVMoE$^{\dagger}$~\cite{cheng2024mixtures}
        & 350.6 & 25.8 & 404.0 & 34.9 & 8.8$^{\ast}$ & 1.8$^{\ast}$ & 171.4$^{\ast}$ &  \underline{82.6} \\
        Mettle$^{\ddagger}$~\cite{zhou2025mettle}
        & 337.5 & 22.9 & 338.0 & 23.0 & 3.4$^{\ast}$ & 1.8$^{\ast}$ & 130.8$^{\ast}$ &  82.0\\
        \midrule
        \rowcolor{takebg}
        \shortstack[l]{Stage adapter w/o HAViST}
        & 268.6 & 3.2 & 269.6 & 3.5 & 6.1 & 1.5 & 175.5 &  74.5 \\
        \rowcolor{takebg}
        \shortstack[l]{Stage adapter w/ HAViST}
        & 268.6 & 3.2 & 269.6 & 3.5 & 6.1 & 1.5 & 175.5 &  \textbf{83.0} \\
        \bottomrule
    \end{tabular}%
    }
\end{table*}

%% file: tables/avqa_comparison.tex
\begin{table*}[t]
    \centering
    \caption{Answer accuracy and efficiency comparison on MUSIC-AVQA.
    $\dagger$ marks literature
    parameter statistics and accuracies,
    except Mettle accuracy ($\ddagger$),
    which is from our reproduction. $\ast$ marks reproduced baseline costs on one A6000 GPU with batch size of 1.
    Both stage-adapter variants include an extra LoRA. Best and second-best results are \textbf{bolded} and \underline{underlined}.
    }
    \label{tab:avqa-comparison}
    \footnotesize
    \setlength{\tabcolsep}{3.5pt}
    \renewcommand{\arraystretch}{1.10}
    \resizebox{0.97\textwidth}{!}{%
    \begin{tabular}{@{}lccccccccccc@{}}
        \toprule
        & \multicolumn{2}{c}{Backbone + adapters}
        & \multicolumn{2}{c}{Full model}
        & \multicolumn{3}{c}{Backbone + adapter GPU costs} & \multicolumn{4}{c}{Accuracy (\%)} \\
        \cmidrule(lr){2-3} \cmidrule(lr){4-5} \cmidrule(lr){6-8}
        Method & \shortstack{Total\\(M)} & \shortstack{Adapter\\trainable (\%)}
        & \shortstack{Total\\(M)} & \shortstack{Trainable\\(\%)}
        & \shortstack{Training proxy\\memory (GB)} & \shortstack{Inference\\memory (GB)}
        & \shortstack{Inference\\latency (ms)} & AQ & VQ & AVQ & Overall \\
        \midrule
        LAVisH$^{\dagger}$~\cite{lin2023vision}
        & 360.8 & 27.9 & 372.6 & 29.5 & 7.8$^{\ast}$ & 1.9$^{\ast}$ & 160.3$^{\ast}$ &  75.4 & 79.6 & 70.1 & 73.6 \\
        DG-SCT$^{\dagger}$~\cite{duan2023cross}
        & 447.2 & 41.8 & 517.6 & 49.1 & 10.5$^{\ast}$ & 2.2$^{\ast}$ & 193.1$^{\ast}$ &  \underline{77.4} & 81.9 & \underline{70.7} & 74.8 \\
        AVMoE$^{\dagger}$~\cite{cheng2024mixtures}
        & 373.0 & 30.3 & 443.5 & 40.5 & 12.6$^{\ast}$ & 1.9$^{\ast}$ & 259.6$^{\ast}$ &  \textbf{77.6} & \textbf{82.7} & \textbf{71.9} & \textbf{75.7} \\
        Mettle$^{\ddagger}$~\cite{zhou2025mettle}
        & 278.0 & 6.4 & 289.8 & 9.3 & 1.7$^{\ast}$ & 1.5$^{\ast}$ & 112.7$^{\ast}$ &  74.3 & 78.7 & 69.5 & 73.1 \\
        \midrule
        \rowcolor{takebg}
        Stage adapter w/o HAViST
        & 268.6 & 3.2 & 277.7 & 6.3 & 6.1 & 1.5 & 175.5 &  73.4 & 80.2 & 69.1 & 72.8 \\
        \rowcolor{takebg}
        Stage adapter w/ HAViST
        & 268.6 & 3.2 & 277.7 & 6.3 & 6.1 & 1.5 & 175.5  & 75.8 & \underline{82.3} & \textbf{71.9} & \underline{75.3} \\
        \bottomrule
    \end{tabular}%
    }
\end{table*}

%% file: sec/5_limitations.tex
\section{Limitations}
\label{sec:limitations}
Based on previous analysis and results, we summarize the main limitations below. First, HAViST requires extra teacher costs from offline MLLM inference. Second, the temporal module leaves finer temporal and causal streaming unexplored. Thirdly, more downstream tasks can be explored to demonstrate the generality of HAViST.

%% file: sec/6_conclusion.tex
\section{Conclusion}
\label{sec:conclusion}

We have presented HAViST, a lightweight framework for distilling joint audio-visual priors from an MLLM into frozen unimodal encoders. Our study reveals three key insights into heterogeneous multi-modal distillation: (i) both local token alignment and segment-level relation supervision are needed to transfer fine-grained spatial-temporal structure; (ii) audio benefits from visual cues early while vision relies on audio late, making multi-stage interaction far more effective than single-point fusion; and (iii) learnable token resampling is only needed during pretraining. Discarding the teacher and resamplers after distillation leaves native representations intact, enabling a single lightweight initialization to generalize across segmentation, event localization, and question answering. We hope this pretrain-then-decouple paradigm inspires broader distillation of foundation priors into streaming-ready encoders.
\section*{LLM Usage Statement}
Large language models were used strictly as writing and coding assistants to polish the manuscript text, format tables, and generate plotting scripts. All experimental designs, empirical results, scientific claims, and citations were independently conducted and verified by the authors, who take full responsibility for the integrity and accuracy of this work.


%% file: sec/5_appendix.tex
\clearpage
\renewcommand{\thepage}{S\arabic{page}}
\setcounter{page}{1}
\appendix
\setlength{\textfloatsep}{10pt plus 2pt minus 2pt}
\setlength{\dbltextfloatsep}{10pt plus 2pt minus 2pt}
\setlength{\floatsep}{8pt plus 2pt minus 2pt}
\setlength{\dblfloatsep}{8pt plus 2pt minus 2pt}
\renewcommand{\dbltopfraction}{0.9}
\renewcommand{\textfraction}{0.08}

\twocolumn[{
\begingroup
  \let\newpage\relax
  \renewcommand{\twocolumn}[1][]{#1}
  \maketitlesupplementary
\endgroup
\pdfbookmark[0]{Appendix contents}{appendix-contents}
\begin{appendixcontents}
  \noindent\textbf{\large Appendix}\hfill\textcolor{costateal}{Contents}
  \par\vspace{7pt}
  \appendixcontentsentry{app:stage-residual}
  \appendixcontentsentry{app:temporal-relations}
  \appendixcontentsentry{app:avs-branches}
  \appendixcontentsentry{app:ablations}
  \appendixcontentsentry{app:backbones}
  \appendixcontentsentry{app:efficiency}
  \appendixcontentsentry{app:fusion-semantics}
  \appendixcontentsentry{app:task-failures}
\end{appendixcontents}
}]

\section{Stage-wise Residual Measurement}
\label{app:stage-residual}

\noindent\textbf{Model and data.}
We analyze the student after ten epochs of distillation, before downstream
adaptation.
We use 500 clips from the official VGGSound test split: five clips from
each of 100 classes, selected with seed 42.
Each clip contains ten aligned one-second audio-visual segments, processed
using the pretraining input recipe.
The model is evaluated without parameter updates.

\noindent\textbf{Relative update strength.}
For clip $c$, stage $s$, and modality $m\in\{a,v\}$, let
$X_{c,s}^m$ denote the input to the stage adapter and
$\Delta_{c,s}^m$ its gated spatial residual, including the learned scalar
gate, up-projection, and FFN.
The temporal residual is excluded to isolate cross-modal exchange.
We report
\begin{equation}
    r_s^m = \frac{100}{C}\sum_{c=1}^{C}
    \frac{\|\Delta_{c,s}^m\|_{\mathrm{F}}}
         {\|X_{c,s}^m\|_{\mathrm{F}}},
    \qquad C=500.
\end{equation}
Each Frobenius norm aggregates all tokens, channels, and seconds within
one clip.
We average the clip-wise ratios, so each clip has equal weight.
The audio residual measures visual-to-audio updates; the visual residual
measures audio-to-visual updates.
Backbones and their inputs use bfloat16, while residuals and norms are
computed in float32.
The stored clip ratios are averaged in float64 for plotting.

\section{Temporal Relation Visualization}
\label{app:temporal-relations}

We compare the same distilled student with a control trained without the
temporal relation loss after ten epochs of pretraining, before downstream
adaptation.
The two students share the same architecture, including the BiLSTM and
temporal self-attention, and all other loss coefficients.
We use 100 fixed clips from the official VGGSound test split, with one
clip from each of 100 classes, selected independently of model results.

The maps visualize the feature-relation distributions used by
$\mathcal{L}_{\mathrm{tmp}}$.
We pool the final native tokens within each second, compute pairwise
cosine similarities at temperature $\tau=0.05$, mask the diagonal, and
apply row-wise softmax.
Teacher features come from the frozen TND caches used during training;
student features are taken before resampling and projection.
Teacher pooling retains the original bfloat16 rounding convention.
Fig.~\ref{fig:temporal-relations} averages the clip-wise distributions
for each model and modality, using a shared linear color scale from
0 to 40\% with no clipping.

For quantitative comparison, we compute $D_{\mathrm{KL}}(P^{\mathrm{T}}
\|P^{\mathrm{S}})$ per row and then average over rows and clips.
The reported values are mean clip-wise KL divergences, rather than KL
divergences between the averaged maps.
To describe local relations, we sum the probabilities assigned to the
immediately preceding and following segments, using one neighbor at each
clip boundary, and average over query segments and clips.
The teacher, HAViST, and loss-ablation adjacent-segment masses are
35.8\%, 36.4\%, and 27.8\% for audio, and
36.6\%, 35.8\%, and 46.1\% for vision, respectively.

\section{AVS Branch Interventions}
\label{app:avs-branches}

Fig.~\ref{fig:avs-branch-comparison}b evaluates all 64 official MS3 test clips,
each containing five annotated frames.
For the spatial intervention, we zero the learned spatial residual gates
in both modalities at all four stage adapters.
For the temporal intervention, we zero the corresponding temporal gates.
The other branch and the AVS decoder, including its temporal modules,
remain active.
The interventions use $224\times224$ frames and evaluate in float32
with TF32 disabled; model weights and the decoder remain unchanged.
Masks use a zero-logit threshold and the native AVS frame-wise IoU
convention, averaged over all test frames.
For the error analysis, foreground recall is $\mathrm{TP}/(\mathrm{TP}+\mathrm{FN})$
and the background pixel false-positive rate is
$\mathrm{FP}/(\mathrm{FP}+\mathrm{TN})$ at the same threshold.
We compute each fraction per frame and average over frames with a
nonzero denominator.

The full, spatial-off, and temporal-off test mIoUs are 64.3\%, 47.8\%,
and 63.1\%, respectively.
The paired full-minus-off gains are 16.5 and 1.2 points.
Using 2,000 paired clip bootstrap resamples with seed 42 gives 95\%
intervals of $[12.3,20.4]$ and $[0.2,2.1]$ points.
These intervals describe variation across test clips.

\begin{figure*}[t]
    \centering
    \includegraphics[width=\linewidth]{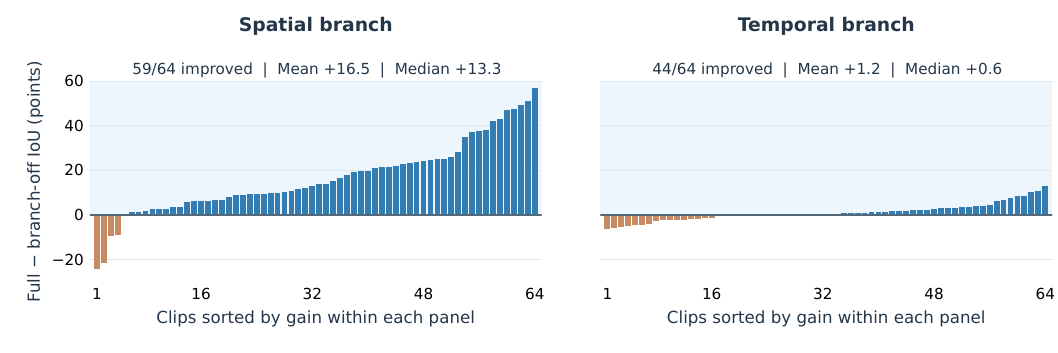}
    \caption{\textbf{Distribution of branch contributions on MS3.}
    Each bar is full-model minus branch-off IoU for one test clip,
    averaging its five frames. Clips are sorted independently in each
    panel; both panels use the same vertical scale.
    Blue and orange indicate improvements and degradations, respectively.}
    \label{fig:avs-branch-distribution}
\end{figure*}

\noindent\textbf{How broadly do the branches help?}
Fig.~\ref{fig:avs-branch-distribution} resolves the aggregate gains into
paired differences for all 64 test clips. Enabling the spatial branch
improves 59 clips and degrades five, with a median gain of 13.3 points.
Its mean gain of 16.5 points therefore accompanies a benefit across most
clips, rather than only a few large improvements.
The temporal branch improves 44 clips and degrades 20, with a median
gain of 0.6 points and mean gain of 1.2 points.
Temporal context provides a smaller, more sample-dependent refinement;
the positive average does not imply that every clip benefits.
These are interventions on the same trained model, with its decoder
unchanged, and do not estimate the performance of retrained alternatives.

Fig.~\ref{fig:avs-branch-comparison}a uses the validation clip
\texttt{xLXcCv45AYg\_20} at $t=1$\,s. Its spatial-off, temporal-off, and
full-model frame IoUs are 16.5\%, 81.9\%, and 85.6\%, respectively.
The visualization browser covers all 64 validation clips and gives a
full-model mIoU of 67.6\% on that split.
The corresponding full-model test mIoU is 64.3\%.

\input{tables/avs_failure_cases}

\noindent\textbf{Limits of aggregate branch gains.}
Tab.~\ref{tab:avs-failure-cases} records three diagnostic extremes,
not typical examples. Case A fails under all three settings; cases B
and C have the largest negative spatial and temporal contributions,
respectively. This distinguishes failures shared across settings from
regressions associated with a branch intervention.
App.~\ref{app:task-failures} analyzes the complete failure distribution
and shows six mask-level examples, including both missed and excess
foreground.

\section{Ablation Protocol and Sources}
\label{app:ablations}

The ablations use HTS-AT and Swin-V2-L with LoRA and task-specific AVE or
AVS heads.
We report recorded best downstream scores for each design comparison.
These are single-run results; we do not estimate variation across seeds.
The objective ablations and adapter-placement study use the documented
HAViST reference of 83.0\% AVE accuracy and 64.3\% MS3 mIoU.
The token-resampling study compares interpolation and learned resampling
in the token-distillation configuration, before adding the full set of
distillation objectives.

Removing $\mathcal{L}_{\mathrm{sp}}$, $\mathcal{L}_{\mathrm{tmp}}$, or
$\mathcal{L}_{\mathrm{fus}}$ sets its coefficient to zero.
The temporal-loss ablation retains the BiLSTM and temporal self-attention.
Removing spatial supervision also removes its pretraining-only token
resamplers; these modules are discarded downstream in both settings.
The recorded objective-ablation summary quantifies AVE changes of
$-3.6$, $-1.8$, and $-3.1$ points for the spatial, temporal, and fusion
terms, respectively, and a $-2.8$-point MS3 change for the spatial term.
For the temporal- and fusion-loss ablations, we adapt the corresponding
pretrained students on MS3 for thirty epochs with seed 42 and batch size 4.
Both use $224\times224$ frames, one-second audio chunks tiled to ten seconds, and the
same decoder, while updating LoRA, stage adapters, and the task head.
The best test mIoU is 64.0\% and 63.9\%, respectively.

The S4/MS3 resampling evaluations use $224\times224$ frames, one-second audio chunks tiled to ten seconds, batch
size 4, seed 42, and the same task-specific decoder and adaptation mode.
The final-stage placement variant retains both spatial and temporal
branches only at stage~4; the reference uses all four stages.
The all-stage S4 reference reaches 82.3\% mIoU.

\input{tables/temporal_placement}

\noindent\textbf{Where should temporal interactions occur?}
Tab.~\ref{tab:temporal-placement} keeps spatial branches at all four
stages and varies only the temporal configuration. Restricting temporal
branches to stages~3--4 retains their width of 128 and two attention heads,
but reduces recorded AVE accuracy from 83.0\% to 82.6\%.
Concentrating temporal modeling at stage~4, with width 256 and four heads,
reaches 82.0\% despite a similar total stage-adapter budget to the
all-stage model. Thus, greater capacity at the final stage did not
recover the performance of distributed temporal interactions in these
runs. The last-two-stage variant instead offers a smaller adapter budget
with a modest recorded accuracy trade-off.
All configurations use ten pretraining epochs and the same loss weights.
These single-run comparisons support the design choice but do not
establish significance across seeds.

Fig.~\ref{fig:teacher-choice}a compares frozen last-layer features.
The extractor remains frozen; only the readout and AVE head
are trained. The Jina-v5 and Qwen3-Omni last-layer bars use per-modality
mean pooling, a 256-dimensional projection, a 64-dimensional classifier
hidden layer without LayerNorm, learning rate $4\times10^{-4}$, batch
size 64, StepLR, and seed 123. Their best test accuracies within twenty
epochs, with early stopping after six epochs without improvement, are
74.9\% and 77.4\%, respectively.

WAVE's last-layer readout mean-pools the visual and audio features.
Its head uses 256 hidden units with LayerNorm, learning rate
$4\times10^{-4}$, batch size 64, StepLR decay 0.35 every three epochs,
and up to
twenty epochs with early-stopping patience six.
WAVE reports the mean over seeds $\{123,42,2024\}$:
$80.4\pm0.1$\%; its error bar shows the reported seed standard
deviation. The other frozen bars are single-run best scores.
These recorded configurations differ in head capacity and seed protocol;
they do not isolate teacher identity or measure transfer to a distilled
student.

Fig.~\ref{fig:teacher-choice}b compares the recorded student recipes.
The Qwen3-Omni bar reports pooled-distillation accuracy
(82.1\%), using an eight-layer pooled readout.
The WAVE bar uses the full HAViST reference (83.0\%), also reported in
Tab.~\ref{tab:ave-comparison}.
Both use HTS-AT/Swin-V2-L students with LoRA and stage adapters, but their
teacher readouts and distillation objectives differ.
These recipe comparisons guide teacher selection and do not isolate
teacher identity under a matched protocol.
The two panels evaluate different pipelines; no Jina-distilled student
result is available in the inspected records.

The downstream LoRA comparison contrasts tuned and frozen LoRA.
The frozen variants retain the pretrained LoRA weights and update
stage adapters and task heads, using seed 42, batch size 4,
$224\times224$ frames, and one-second audio chunks tiled to ten seconds.
AVE uses ten downstream epochs and S4/MS3 use thirty; the best test
score across epochs is reported. Adapter learning rate is
$5\times10^{-4}$; head learning rates are $5\times10^{-4}$ for AVE
and $10^{-4}$ for AVS.
The tuned row reuses HAViST's recorded AVE accuracy of 83.0\% and
S4/MS3 mIoUs of 82.3\%/64.3\%.

\begin{figure*}[!t]
    \centering
    \includegraphics[width=\linewidth]{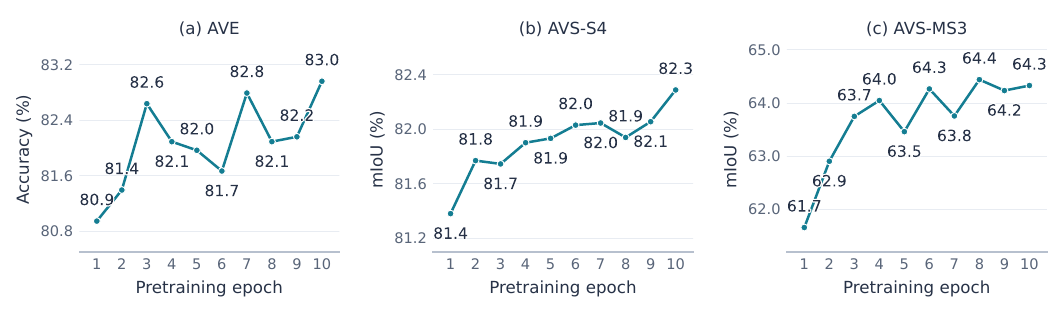}
    \caption{\textbf{Transfer across pretraining epochs.}
    Downstream AVE accuracy and AVS mIoU after adaptation from successive
    epochs of the same ten-epoch pretraining run.
    Each value is the best test score across downstream epochs;
    labels show percentages to one decimal place.}
    \label{fig:checkpoint-transfer}
\end{figure*}

\noindent\textbf{Transfer across pretraining epochs.}
\label{app:checkpoint-transfer}
Fig.~\ref{fig:checkpoint-transfer} tracks downstream transfer after each
epoch of HAViST pretraining.
Much of the recorded MS3 improvement appears within the first four
epochs; it reaches 64.4\% at epoch~8 and 64.3\% at epoch~10,
while S4 improves more gradually.
These curves suggest that useful transfer emerges early, while later
gains depend on the downstream task.

Downstream adaptation updates LoRA, all four stage adapters, and the task
head while
keeping backbone weights fixed, using $224\times224$ frames and
one-second audio chunks tiled to ten seconds.
AVE uses ten downstream epochs and S4/MS3 use thirty; each point reports
the best test score across downstream epochs.
Learning rates are $2\times10^{-4}$ for LoRA and
$5\times10^{-4}$ for stage adapters; head rates are
$5\times10^{-4}$ for AVE and $10^{-4}$ for AVS.
The curves do not establish significant differences between nearby
epochs or estimate variation across seeds.

\section{Additional Backbone Configurations}
\label{app:backbones}

\input{tables/backbone_comparison}

Tab.~\ref{tab:backbone-comparison} supplements the main
Swin-V2-L/HTS-AT configuration with an EUPE/HTS-AT alternative.
We reuse the recorded downstream results, retaining their original
training protocols.

\noindent\textbf{EUPE/HTS-AT.}
The visual encoder is EUPE ViT-B/16~\cite{zhu2026eupe}; the audio encoder
remains HTS-AT. This configuration uses the same three distillation objectives
with weights 1, 1, and 0.5 for spatial, fusion, and temporal supervision,
respectively, and activates only the final-stage spatial-temporal adapter.
Both backbone networks are fine-tuned during pretraining.

Downstream adaptation freezes the pretrained backbone weights and trains
fresh rank-16 LoRA modules, the stage adapter, and a task-specific head.
All four tasks use seed 42, $224\times224$ frames, and one-second audio
chunks tiled to ten seconds. AVE uses 15 epochs at batch size 16;
S4 and MS3 use 30 epochs at batch size 4; MUSIC-AVQA uses 30 epochs at
batch size 8. The AVQA head consumes pooled features without the spatial
and question-guided grounding used by the main HAViST configuration.
The resulting AVE accuracy, S4 mIoU, MS3 mIoU, and AVQA accuracy are
81.9\%, 82.3\%, 65.1\%, and 75.0\%, respectively.

\noindent\textbf{Interpretation.}
These experiments demonstrate compatibility with an alternative visual
encoder while retaining HTS-AT. Differences in pretraining duration, backbone
fine-tuning, adapter placement, and downstream schedules and heads
preclude attributing cross-row performance differences solely to encoder
choice. A matched comparison of the full HAViST recipe across backbone
pairs remains unreported.

\section{Efficiency Profiling and Result Sources}
\label{app:efficiency}

\noindent\textbf{Parameter scopes.}
In Tabs.~\ref{tab:avs-comparison}--\ref{tab:avqa-comparison}, the
backbone/adapter subtotal sums Swin-V2-L, HTS-AT and adaptation modules,
including LoRA. Its trainable percentage divides trainable adapter/LoRA
weights by this subtotal; tuned backbone weights, task heads, question
encoders and bypassed PVT modules are excluded from the numerator.
Task modules and PVT are also excluded from the subtotal.
The AVE LAVisH/DG-SCT token downsampler is included in the subtotal but
frozen under the recorded training rule.
Full-model columns retain the previously reported total and training
scope; AVE literature budgets can differ from local component counts.
All new ratios are computed before rounding from the component records
in Tabs.~\ref{tab:avs-parameter-components}
and~\ref{tab:classification-parameter-components}.

\input{tables/avs_parameter_components}
\input{tables/classification_parameter_components}

\noindent\textbf{Common measurement settings.}
GPU profiles in Tabs.~\ref{tab:avs-comparison}--\ref{tab:avqa-comparison}
measure one clip through the audio/visual backbones and adapters only,
including waveform feature extraction. Task heads, question encoders,
negative-video passes, bypassed PVT modules, teacher-alignment projectors
and pretraining resamplers are removed from the profiled model.
Main-table measurements use float32 (TF32 disabled), batch size 1,
and the same RTX A6000 with no concurrent GPU processes.
Inference averages three groups of 20 synchronized passes after ten
warm-ups per run. Student costs pool two matching runs per clip length;
reported memory is the larger peak. Peak allocated inference memory is
measured before optimizer allocation. Training memory is a proxy from three
forward/backward/AdamW steps on the average squared native-feature
outputs, using recorded parameter freezing rules. It includes gradients
and optimizer states, but does not represent task-loss training or
distillation memory. Synthetic inputs and random weights measure
architecture costs separately from accuracy. LoRA remains unmerged in
the main tables to match the counted architecture.

\noindent\textbf{Deployment precision.}
Tab.~\ref{tab:lora-deployment-cost} separately measures the effect of
merging LoRA and casting the student's backbones to BF16 while keeping
stage adapters in FP32. The merged FP32 outputs are checked against the
unmerged network with nonzero LoRA weights. These paired measurements
isolate deployment choices; BF16 timings are not mixed with FP32 baseline
timings to rank methods. In an additional five-frame diagnostic (five
groups of 40 passes), bypassing stage adapters reduces merged-FP32 latency
from 83.5 to 63.8 ms. Their first stage exchanges 4,096 audio and 3,136
visual tokens: few trainable parameters can still incur substantial
attention cost. Larger visual inputs and a different audio-tiling recipe
also limit attributing cross-method latency differences solely to adapters.

\input{tables/lora_deployment_cost}

Full-model parameter counts retain their documented scope; in particular,
AVE/AVS trainable counts follow freezing flags, while AVQA counts
parameters receiving gradients in the original task forward.
Student counts exclude the two unused teacher-alignment projectors
(8.3M); native-feature and task-output equivalence was verified before
and after their removal.

\noindent\textbf{AVS.}
S4 and MS3 are profiled separately with five-frame clips and float32
weights. Baselines use $192\times192$ frames and repeat one-second audio
chunks to five seconds; the student uses $224\times224$ frames and
ten-second tiling. Parameter counts include the full model and AVS
decoder; GPU costs stop at native features before the decoder.
The two student variants share one architecture profile per task.
Mettle mIoUs are from our reproduction. Published DG-SCT and AVMoE scores
follow Mettle~\cite{zhou2025mettle}, while dual-encoder LAVisH scores
follow AVMoE~\cite{cheng2024mixtures}.
AVS parameters are counted from local implementations. LAVisH GPU costs
use a local dual-encoder reconstruction; its published mIoU is not
re-evaluated with this implementation.
The S4 and MS3 F-scores are 90.1\% and 73.9\%, respectively.

\noindent\textbf{AVS parameter composition.}
Tab.~\ref{tab:avs-parameter-components} decomposes every AVS configuration
in the main comparison using the same registered-parameter convention.
The LAVisH reconstruction, DG-SCT and AVMoE retain an 81.4M PVT encoder
that is bypassed in their Swin/HTS-AT forward but remains in the total.
Their counts therefore describe the retained implementations.
HAViST's adaptation modules comprise 2.2M LoRA, 3.1M spatial-branch and
3.2M temporal-branch parameters; the latter two form the adapters column.
Its decoder contains a separate 42.9M temporal module, whereas Mettle's
MS3 decoder omits that module. This decoder difference accounts for
most of the 40.6M total-parameter gap between HAViST and Mettle on MS3.
S4 and MS3 retain their recorded configurations rather than assuming
identical adapter widths or decoder structures across tasks.

\noindent\textbf{AVE.}
We use randomly initialized models and synthetic ten-segment clips.
Baselines use $192\times192$ frames; the student uses
$224\times224$ frames. All use float32, with frozen backbone weights
during memory profiling. LAVisH uses its original separate-encoder adapter
with DG-SCT's backbone alignment, mean spatial pooling, and no guided
channel/spatial attention. With its AVE head, this reconstruction matches
374.9M total parameters and a 30.6\% trainable ratio; GPU profiling
excludes the head. The local AVMoE full model has 362.7M parameters,
versus the reported 404.0M; its profiled backbone/adapter subtotal is 350.6M. Mettle accuracy is from our reproduction;
the other baseline accuracies retain their literature sources.
Resolution and implementation differences limit attribution
of cost differences solely to architecture.
Tab.~\ref{tab:classification-parameter-components} separates the local
component counts from the main-table budgets. LAVisH, DG-SCT and AVMoE
each include a 12.1M temporal module within the AVE head.

\noindent\textbf{AVQA.}
Profiles cover the baselines and the pooled-head student control, using ten-frame positive clips and float32 weights.
Question encoders, matching/answer heads and negative-video passes are
excluded. Baselines use $192\times192$ frames; the student uses
$224\times224$. Full-model trainable counts include parameters receiving
gradients in the original task model; full totals include all registered
parameters. LAVisH uses its original adapters with DG-SCT's
separate-encoder alignment. Parameter and cost columns describe these
local implementations, whose budgets differ from published configurations.
The final HAViST grounding-head model has no corresponding parameter or
cost profile, so its entries remain unreported.
Tab.~\ref{tab:classification-parameter-components} separates the question
encoder, which has 23.7M parameters in DG-SCT/AVMoE and 2.7M in the other
profiled heads, from the remaining task modules.

LAVisH, DG-SCT, and AVMoE accuracies follow the modality-separate
comparison in AVMoE~\cite{cheng2024mixtures}; Mettle uses our recorded
reproduction. The selected HAViST model uses 15 epochs, an effective
batch size of 8, and 60,150 updates. Its modality breakdown comes from
a later diagnostic evaluation, while overall accuracy retains the
training-best result. The control differs in initialization, head, and
training configuration, so it is not a matched estimate of the
pretraining gain.

\section{Fusion Loss and Native Clip Semantics}
\label{app:fusion-semantics}
\begin{figure*}[!t]
    \centering
    \includegraphics[width=\linewidth,trim=0 30bp 0 2bp,clip]{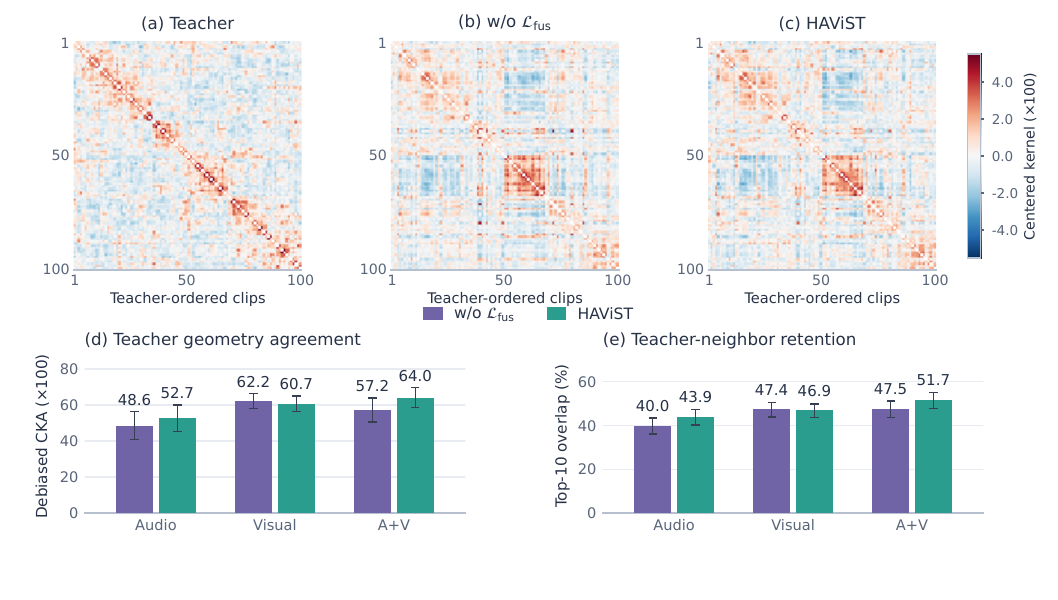}
    \caption{\textbf{Fusion supervision shapes native clip semantics.}
    (a--c) Clip-similarity matrices for 100 fixed VGGSound test clips,
    ordered using teacher similarities only. Matrices are U-centered,
    normalized to unit Frobenius norm and displayed at the same scale;
    the diagonal is excluded.
    (d) Agreement with the teacher's global fusion semantics.
    (e) Overlap with the teacher's ten nearest clips.
    Labels show point estimates; error bars are conditional 95\% intervals
    described below.}
    \label{fig:fusion-loss-semantics}
\end{figure*}

\begin{figure*}[t]
    \centering
    \includegraphics[width=\linewidth]{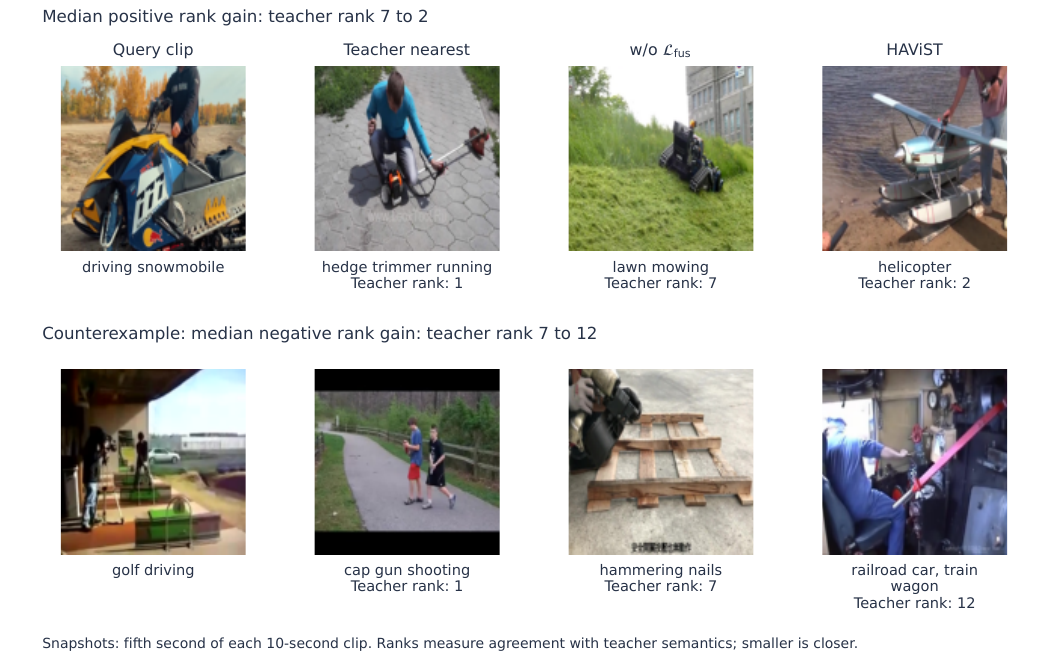}
    \caption{\textbf{Fusion supervision: an improvement and a counterexample.}
    Columns show a query, the teacher's nearest clip, and the nearest clips
    retrieved by students without and with fusion supervision.
    Teacher rank measures how the teacher orders each retrieved clip
    relative to the query; lower is better. Images show the fifth second,
    while retrieval uses whole-clip representations.}
    \label{fig:fusion-loss-cases}
\end{figure*}

\noindent\textbf{Comparison setup.}
We compare the full student and the fusion-loss ablation after ten
pretraining epochs, using the same 100 previously selected official
VGGSound test clips, one per class. Both retain spatial and temporal
supervision and use the same data, optimizer and training schedule.
The ablation sets the fusion-loss weight to zero and omits its
pretraining-only fusion resampler. Native student features are extracted
with both adapter branches active; no classifier or additional projection
is fitted for this analysis.

\noindent\textbf{Semantic geometry.}
We average native audio and visual features over ten seconds and
L2-normalize each modality. The joint clip kernel is the mean of their
cosine-similarity matrices, giving the modalities equal weight.
The reference kernel averages the cosine matrices of the teacher's two
global readouts, $f_{\mathrm{end}}^{\mathrm{T}}$ and
$f_{\mathrm{last}}^{\mathrm{T}}$.
We measure debiased linear centered kernel alignment
(CKA~\cite{kornblith2019similarity}) using the normalized Frobenius inner
product of U-centered kernels, with diagonals zeroed.
We also report the fraction of each student's top-ten neighbor set that
overlaps the teacher's, excluding the query itself.

\noindent\textbf{Findings.}
Joint CKA increases from 57.2 to 64.0 on the $\times100$ scale, and
teacher-neighbor overlap increases from 47.5\% to 51.7\%
(Fig.~\ref{fig:fusion-loss-semantics}).
Audio CKA increases from 48.6 to 52.7, while visual CKA changes from
62.2 to 60.7. Fusion supervision thus improves the measured organization
of joint clip representations, with different effects across modalities.
The nearest retrieved clip remains unchanged for 55 of 100 queries;
its teacher rank improves for 23 and worsens for 22.
These diagnostics concern teacher-semantic agreement in native features,
not downstream accuracy.

\noindent\textbf{Uncertainty.}
CKA intervals use a leave-one-clip-out jackknife with normal intervals.
Neighbor-overlap intervals use 2,000 paired query bootstrap draws with
seed 42 and a fixed candidate pool.
They describe clip variability, not variation across training seeds.

\noindent\textbf{Qualitative changes and counterexamples.}
Fig.~\ref{fig:fusion-loss-cases} shows one query nearest the median
positive teacher-rank gain and one nearest the median negative gain,
with ties broken by clip name. For the snowmobile query, the selected
neighbor's teacher rank improves from 7 to 2.

\noindent\textbf{Failure of local semantic agreement.}
For the golf query, fusion supervision changes the nearest retrieved clip
from \emph{hammering nails} to \emph{railroad car, train wagon}, moving it
farther down the teacher's ranking (7 to 12). This is a local regression
despite improved joint CKA and top-ten overlap on average.

Matching global
fusion targets does not guarantee preservation of each query's nearest
neighbor. Moreover, the teacher's own nearest clip is labeled
\emph{cap gun shooting}. Teacher agreement therefore provides a relational
target, not a guarantee of event-label identity; whole-clip similarities
also do not establish which visible object is sounding. This case
motivates evaluating semantic transfer together with task-specific
localization and reasoning errors.

\section{Failure Distributions and Representative Cases}
\label{app:task-failures}
\begin{figure*}[!t]
    \centering
    \includegraphics[width=\linewidth,trim=0 7bp 0 10bp,clip]{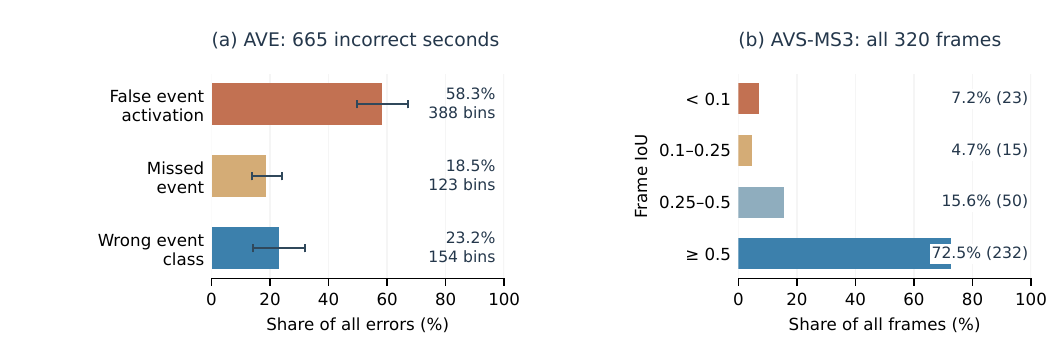}
    \caption{\textbf{Failure distributions over complete test sets.}
    (a) All 665 incorrect AVE seconds, partitioned into false activations,
    missed events, and wrong event classes; bars show shares of errors with
    video-bootstrap 95\% intervals.
    (b) IoU distribution of all 320 AVS-MS3 test frames; labels give
    percentages and counts. Intervals are left-inclusive and right-exclusive,
    except the final bin includes 1.0.}
    \label{fig:failure-population}
\end{figure*}

\noindent\textbf{Evaluation.}
We use all test predictions: 402 AVE clips, 64 AVS-MS3 clips, and
9,185 MUSIC-AVQA questions. These diagnostic evaluations obtain
83.5\% AVE accuracy, 64.3\% AVS mIoU, and 74.5\% AVQA accuracy.
The 95\% intervals use 5,000 bootstrap resamples of video
IDs, preserving within-video dependence; they do not measure
training-seed uncertainty.

\noindent\textbf{AVE: errors concentrate on event presence.}
Errors affect 170/402 clips (42.3\%; 95\% CI 37.6--47.3), including
13 clips with no correct seconds. Of 665 incorrect seconds, 388 are false
event activations, 123 are missed events, and 154 confuse event classes
(Fig.~\ref{fig:failure-population}a).
Presence errors account for 76.8\% of all errors (68.1--85.8), and
147 of the 170 affected clips contain only presence errors.
The imbalance is pronounced: 54.3\% of background seconds receive an
event label, whereas 3.7\% of event seconds are classified as background.
Thus, improving event classification alone leaves the dominant temporal
occupancy errors unresolved.

\noindent\textbf{AVS: mean IoU conceals incomplete masks.}
Despite 64.3\% mean IoU, 88/320 frames fall below 0.5 IoU
(27.5\%; 19.4--35.9), spanning 34/64 videos.
The low-score tail persists at stricter thresholds: 38 frames fall below
0.25 and 23 below 0.1. All 88 low-IoU frames have nonempty reference masks.
In 61 of them, missed foreground exceeds false-positive pixels
(69.3\%; 54.3--83.2); the remaining 27 show the reverse.
These frames average only 36.3\% foreground recall despite a 3.1\%
background false-positive rate. Suppressing background therefore does
not ensure that the sounding region is recovered.
The 29 empty-reference frames remain in the full distribution under the
benchmark's background-accuracy convention.

\input{tables/avqa_failure_statistics}

\noindent\textbf{AVQA: relational errors are disproportionately frequent.}
The full test set contains 2,340 wrong answers
(Tab.~\ref{tab:avqa-failure-statistics}).
Audio--visual location, comparison, and temporal questions have error
rates of 35.7\%, 34.4\%, and 33.3\%, compared with 17.7\% for
existence questions. Together, these three groups contribute
989 errors: 42.3\% of all errors from 31.2\% of test questions.
Visual-only location has a lower 18.6\% error rate.
The groups differ in content and difficulty, so these descriptive gaps
do not isolate the causal cost of adding audio.

\noindent\textbf{Average branch gains are not universal.}
On AVS-MS3, enabling the spatial and temporal branches improves mean
IoU by 16.5 and 1.2 points, respectively, but lowers clip IoU for
5/64 and 20/64 videos. Average gains thus coexist with local regressions,
illustrated by the mask examples below.

\begin{figure*}[!t]
    \centering
    \includegraphics[width=\linewidth]{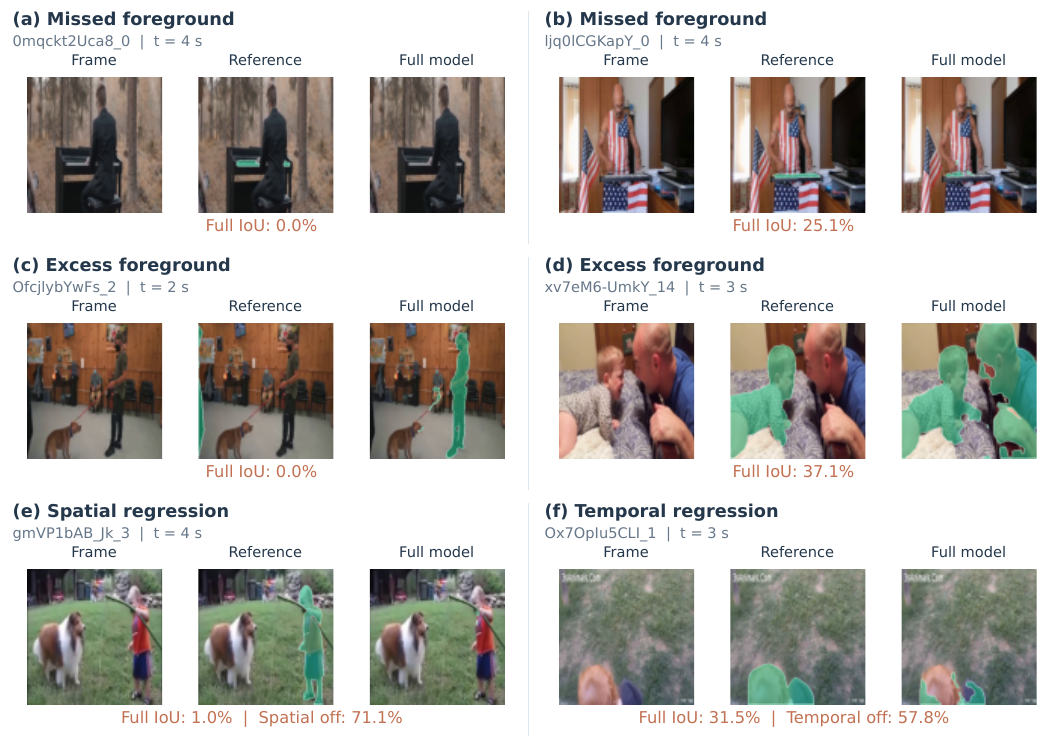}
    \caption{\textbf{Six AVS-MS3 failure examples from the test set.}
    Green overlays show reference and predicted foreground.
    (a--b) Miss-dominated and (c--d) false-positive-dominated frames each
    include a severe and a median-ranked example among frames below 0.5 IoU.
    (e--f) Show the largest frame degradation within the clips most harmed
    by the spatial or temporal branch, with the decoder held fixed.}
    \label{fig:avs-failure-gallery}
\end{figure*}

\noindent\textbf{Background suppression can hide loss of small sources.}
The weak masks in Fig.~\ref{fig:avs-failure-gallery}a--b reflect a
broader size-dependent pattern. When reference foreground occupies at
most 2\% of the image, 25/36 frames have IoU below 0.5 (69.4\%);
for foreground above 10\%, the count is 34/161 (21.1\%).
These are descriptive area groups, not a causal size intervention.
The metric asymmetry matters: missing a small source can destroy
foreground recall while barely changing a background-normalized error
rate. Thus, selective masks are not necessarily well-localized masks.
The excess foreground in (c--d) shows a complementary source-assignment
problem that simply relaxing suppression would not resolve.

\noindent\textbf{Branch gains involve a foreground trade-off.}
Across the five videos harmed by spatial exchange, enabling that branch
reduces foreground recall by 14.9 points while reducing background false
positives by only 0.3 points. Across the twenty videos harmed by temporal
modeling, the corresponding changes are $-4.9$ and $-0.3$ points.
These averages use nonempty-reference frames in the respective subsets.
The local regressions in (e--f) therefore expose more than score
variability: foreground evidence is lost for little additional background
rejection. This motivates input-dependent control of residual updates,
but does not establish that changing the gates or removing a branch
would improve a retrained model.

\begin{figure*}[!t]
    \centering
    \includegraphics[width=\linewidth]{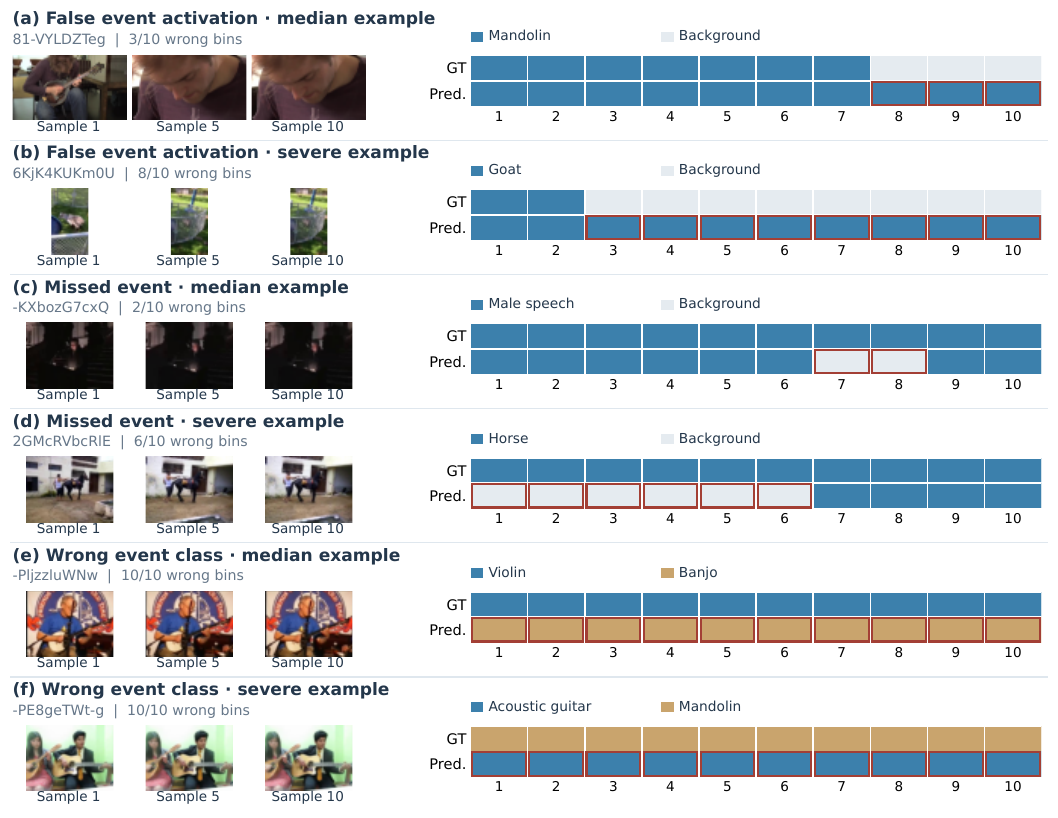}
    \caption{\textbf{Six AVE failures spanning all three error types.}
    Each type includes median- and maximum-error examples among clips
    containing only that error type. Rows show sampled video positions
    1, 5, and 10, followed by reference and predicted labels for all ten
    one-second bins. Red outlines identify errors. These stratified
    examples illustrate the population statistics in
    Fig.~\ref{fig:failure-population}a.}
    \label{fig:ave-failure-cases}
\end{figure*}

\noindent\textbf{Recognizing an event does not calibrate its duration.}
Among 141 clips with annotated background seconds, 98 classify every
active second correctly. Yet 86 of those 98 still predict an event in
background seconds (87.8\%; 95\% CI 80.6--93.9).
Thus, overextension remains even after conditioning on successful event
recognition. The overextension is substantial for brief events: for 66 clips with
at most four active seconds, annotated duration averages 3.0\,s, whereas
predicted event occupancy averages 6.4\,s.
Fig.~\ref{fig:ave-failure-cases}a--b illustrates this persistence;
(c--d) shows that missed intervals also occur. Semantic transfer can
support the right class without calibrating the event/background decision
at each second; explicit activity-boundary supervision is a distinct
objective from matching temporal feature relations.

\noindent\textbf{Persistent class confusions need a different diagnosis.}
Class confusions affect 23 clips, and rows (e--f) mislabel all ten bins.
Their failure would not be repaired by more accurate event boundaries.
Mandolin-to-guitar is the most frequent ordered confusion (18 seconds);
in (f), both instruments are visible. The remaining decision is which
source the annotation associates with the audio, beyond recognizing
candidate objects. Together, these errors separate temporal occupancy
from source identity: improving either one need not correct the other.
The timelines establish annotation disagreement; still frames do not
independently verify the sounding source.

\begin{figure*}[!t]
    \centering
    \includegraphics[width=\linewidth]{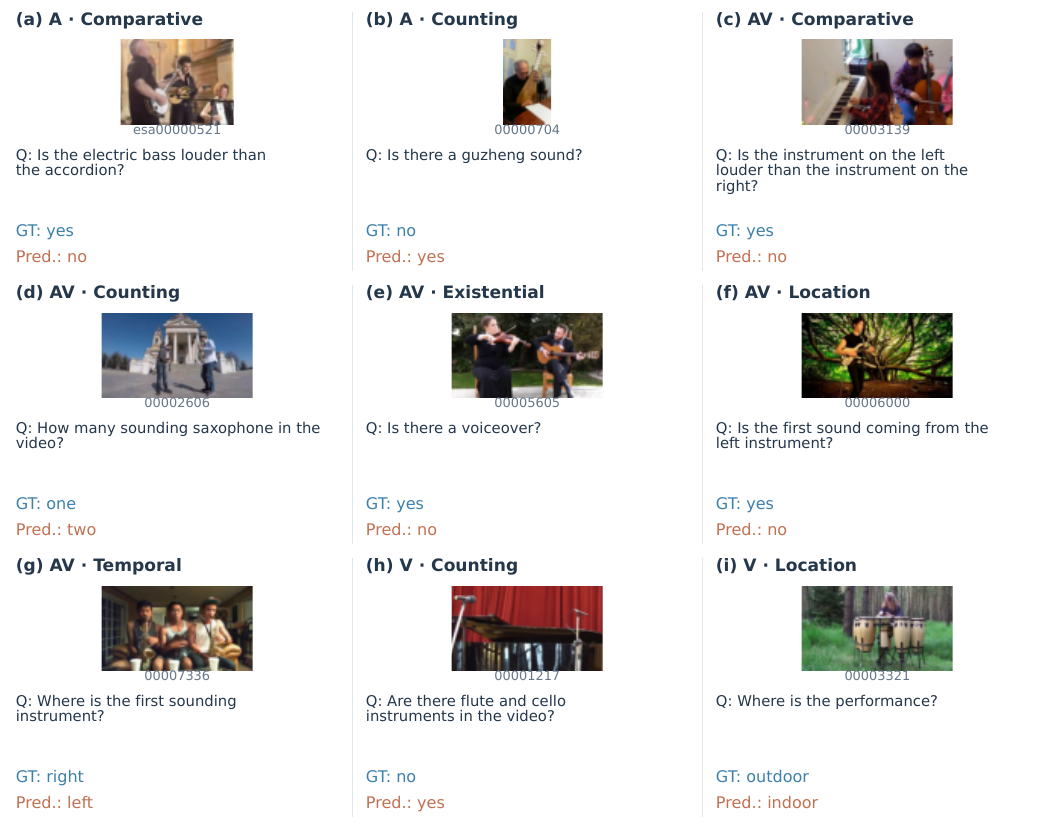}
    \caption{\textbf{Nine MUSIC-AVQA failures covering every question group.}
    A, V, and AV denote audio, visual, and audio--visual questions using
    the dataset's original type labels. Each example is selected from
    its group's most frequent reference/prediction answer confusion.
    Images show sampled position 5 for context; inference uses all ten
    segments. Displayed questions replace underscores with spaces.}
    \label{fig:avqa-failure-cases}
\end{figure*}

\noindent\textbf{Correct visual answers do not guarantee audio--visual binding.}
Of 893 videos with both visual and audio--visual questions, 712 have all
of their visual questions answered correctly. On those same videos,
195/811 audio--visual answers remain wrong (24.0\%; 95\% CI 21.0--27.0).
This within-video diagnostic reduces the explanation that relational
errors simply occur in visually difficult clips, although the observed
visual questions test only part of scene understanding.
Fig.~\ref{fig:avqa-failure-cases}d illustrates the distinction: two
performers are visible, but the question counts sounding sources.
In (g), source location must be bound to onset order. Shared scene
features therefore need to retain the evidence required by the particular
question, rather than only identify visible instruments.

\noindent\textbf{Relation errors are not explained by a constant answer bias.}
For audio--visual comparisons, 196/562 reference-yes questions and
188/553 reference-no questions are wrong (34.9\% and 34.0\%).
The nearly symmetric errors weaken a simple explanation based on always
preferring one binary answer. They instead motivate inspecting the
relative evidence behind the decision, such as which source is louder.
This does not isolate a specific module as the cause, and visual-only
failures in (h--i) remain. More generic cross-modal alignment alone is
therefore not guaranteed to address either relation-specific or unimodal
errors.

\begin{keytakeaway}
\textbf{Takeaway:} Transfer preserves useful semantics, but task decisions
require finer calibration: event duration in AVE, foreground support in
AVS, and question-conditioned source relations in AVQA. Improving average
feature agreement does not guarantee these decisions improve together.
\end{keytakeaway}

%% file: tables/avs_failure_cases.tex
\begin{table}[t]
    \centering
    \caption{\textbf{MS3 failure cases.} Clip IoU (\%), averaged over five
    frames. A has the lowest full-model IoU; B and C have the largest
    spatial- and temporal-branch degradations, respectively, among
    all 64 test clips. Values are rounded to one decimal.}
    \label{tab:avs-failure-cases}
    \footnotesize
    \setlength{\tabcolsep}{3pt}
    \begin{tabular}{lrrr}
    \toprule
    Case / clip & \shortstack{Spatial\\off} & \shortstack{Temporal\\off} & Full \\
    \midrule
    A: \texttt{kgw1OadfJWA} & 0.2 & 0.0 & 0.0 \\
    B: \texttt{gmVP1bAB\_Jk\_3} & 71.3 & 49.8 & 47.3 \\
    C: \texttt{Ox7OpIu5CLI\_1} & 73.4 & 83.0 & 76.8 \\
    \bottomrule
    \end{tabular}
\end{table}

%% file: tables/temporal_placement.tex
\begin{table}[t]
    \centering
    \caption{\textbf{Temporal placement and capacity.} Spatial branches remain
    at all four stages. Adapter counts exclude LoRA and task heads;
    AVE scores are historical single-run best accuracies (\%).}
    \label{tab:temporal-placement}
    \footnotesize
    \setlength{\tabcolsep}{4pt}
    \begin{tabular}{lrrr}
    \toprule
    Temporal stages & Width & Adapters (M) & AVE \\
    \midrule
    \rowcolor{takebg}
    1--4 & 128 & 6.4 & 83.0 \\
    3--4 & 128 & 5.1 & 82.6 \\
    4 (wider) & 256 & 6.4 & 82.0 \\
    \bottomrule
    \end{tabular}
\end{table}

%% file: tables/backbone_comparison.tex
\begin{table*}[t]
    \centering
    \caption{Comparison with an alternative visual encoder.
    AVE and MUSIC-AVQA report accuracy; S4 and MS3 report mIoU, all in percent.
    The Swin-V2-L/HTS-AT row repeats the main HAViST reference.
    Protocols differ across rows (App.~\ref{app:backbones}).}
    \label{tab:backbone-comparison}
    \small
    \setlength{\tabcolsep}{8pt}
    \renewcommand{\arraystretch}{1.12}
    \begin{tabular}{@{}llrrrr@{}}
        \toprule
        Visual encoder & Audio encoder & AVE Acc. & S4 mIoU & MS3 mIoU & AVQA Acc. \\
        \midrule
        Swin-V2-L & HTS-AT & 83.0 & 82.3 & 64.3 & 75.3 \\
        EUPE ViT-B/16 & HTS-AT & 81.9 & 82.3 & 65.1 & 75.0 \\
        \bottomrule
    \end{tabular}
\end{table*}

%% file: tables/avs_parameter_components.tex
\begin{table*}[t]
    \centering
    \caption{\textbf{AVSBench parameter breakdown by component.}
    All entries are in millions and sum to the registered-parameter totals
    in Tab.~\ref{tab:avs-comparison} before rounding.
    Adapters include method-specific tokens, experts, routing and alignment layers.
    Decoder core includes feature projections, multi-scale convolutions, FPN,
    TPAVI and mask prediction; decoder temporal denotes its separate
    \texttt{TemporalAttention} module. PVT is registered but bypassed in the
    profiled forward. HAViST and its no-distillation control share these counts.}
    \label{tab:avs-parameter-components}
    \footnotesize
    \setlength{\tabcolsep}{4pt}
    \renewcommand{\arraystretch}{1.12}
    \begin{tabular}{@{}lrrrrrrrr@{}}
        \toprule
        Method & Swin & HTS-AT & PVT & LoRA & Adapters
        & \shortstack{Decoder\\core} & \shortstack{Decoder\\temporal} & Total \\
        \midrule
        \multicolumn{9}{l}{\textbf{AVSBench-S4}} \\
        \midrule
        LAVisH & 228.8 & 31.3 & 81.4 & 0.0 & 102.1 & 21.8 & 42.9 & 508.4 \\
        DG-SCT & 228.8 & 31.3 & 81.4 & 0.0 & 188.5 & 21.8 & 42.9 & 594.8 \\
        AVMoE & 228.8 & 31.3 & 81.4 & 0.0 & 199.7 & 21.8 & 42.9 & 606.0 \\
        Mettle & 228.8 & 31.3 & 0.0 & 0.0 & 4.0 & 20.6 & 42.9 & 327.6 \\
        HAViST & 228.8 & 31.3 & 0.0 & 2.2 & 6.4 & 20.7 & 42.9 & 332.3 \\
        \midrule
        \multicolumn{9}{l}{\textbf{AVSBench-MS3}} \\
        \midrule
        LAVisH & 228.8 & 31.3 & 81.4 & 0.0 & 110.2 & 21.8 & 42.9 & 516.5 \\
        DG-SCT & 228.8 & 31.3 & 81.4 & 0.0 & 196.6 & 21.8 & 42.9 & 602.9 \\
        AVMoE & 228.8 & 31.3 & 81.4 & 0.0 & 111.1 & 21.8 & 42.9 & 517.4 \\
        Mettle & 228.8 & 31.3 & 0.0 & 0.0 & 10.5 & 21.0 & 0.0 & 291.7 \\
        HAViST & 228.8 & 31.3 & 0.0 & 2.2 & 6.4 & 20.7 & 42.9 & 332.3 \\
        \bottomrule
    \end{tabular}
\end{table*}

%% file: tables/classification_parameter_components.tex
\begin{table*}[t]
    \centering
    \caption{\textbf{AVE and MUSIC-AVQA parameter breakdown by component.}
    Counts are in millions. Local total sums the components before rounding;
    Main total retains the budgets in Tabs.~\ref{tab:ave-comparison}
    and~\ref{tab:avqa-comparison}, including AVE literature values.
    Question denotes the question encoder; Head includes fusion, temporal,
    classification and matching modules. Adapter definitions follow
    Tab.~\ref{tab:avs-parameter-components}.}
    \label{tab:classification-parameter-components}
    \footnotesize
    \setlength{\tabcolsep}{4pt}
    \renewcommand{\arraystretch}{1.12}
    \begin{tabular}{@{}lrrrrrrrr@{}}
        \toprule
        Method & Swin & HTS-AT & LoRA & Adapters & Question & Head
        & \shortstack{Local\\total} & \shortstack{Main\\total} \\
        \midrule
        \multicolumn{9}{l}{\textbf{AVE}} \\
        \midrule
        LAVisH & 228.8 & 31.3 & 0.0 & 102.2 & 0.0 & 12.6 & 374.9 & 374.9 \\
        DG-SCT & 228.8 & 31.3 & 0.0 & 188.6 & 0.0 & 12.6 & 461.3 & 461.3 \\
        AVMoE & 228.8 & 31.3 & 0.0 & 90.5 & 0.0 & 12.1 & 362.7 & 404.0 \\
        Mettle & 228.8 & 31.3 & 0.0 & 77.4 & 0.0 & 0.4 & 338.0 & 338.0 \\
        HAViST & 228.8 & 31.3 & 2.2 & 6.4 & 0.0 & 1.0 & 269.6 & 269.6 \\
        \midrule
        \multicolumn{9}{l}{\textbf{MUSIC-AVQA}} \\
        \midrule
        LAVisH & 228.8 & 31.3 & 0.0 & 100.7 & 2.7 & 9.1 & 372.6 & 372.6 \\
        DG-SCT & 228.8 & 31.3 & 0.0 & 187.1 & 23.7 & 46.7 & 517.6 & 517.6 \\
        AVMoE & 228.8 & 31.3 & 0.0 & 112.9 & 23.7 & 46.7 & 443.5 & 443.5 \\
        Mettle & 228.8 & 31.3 & 0.0 & 17.9 & 2.7 & 9.1 & 289.8 & 289.8 \\
        Pooled control & 228.8 & 31.3 & 2.2 & 6.4 & 2.7 & 6.4 & 277.7 & 277.7 \\
        HAViST & 228.8 & 31.3 & 2.2 & 6.4 & 0.0 & 1.0 & 269.6 & 269.6 \\
        \bottomrule
    \end{tabular}
\end{table*}

%% file: tables/lora_deployment_cost.tex
\begin{table}[t]
    \centering
    \caption{Paired student inference latency (ms) on the same isolated RTX A6000.
    All variants exclude task heads and resamplers. BF16 casts only the backbones;
    stage adapters remain FP32. Values are mean $\pm$ standard deviation across six timing groups from two matching runs;
    these diagnostics do not establish a cross-method ranking.}
    \label{tab:lora-deployment-cost}
    \footnotesize
    \setlength{\tabcolsep}{3pt}
    \resizebox{\columnwidth}{!}{%
    \begin{tabular}{lrrr}
    \toprule
    Input & \shortstack{FP32\\unmerged} & \shortstack{FP32\\merged} & \shortstack{BF16\\merged} \\
    \midrule
    5 frames (AVS) & $89.4 \pm 2.4$ & $85.1 \pm 1.6$ & $52.7 \pm 4.4$ \\
    10 frames (AVE/AVQA control) & $175.5 \pm 1.3$ & $164.2 \pm 1.3$ & $92.5 \pm 5.1$ \\
    \bottomrule
    \end{tabular}}
\end{table}

%% file: tables/avqa_failure_statistics.tex
\begin{table}[t]
\centering
\caption{\textbf{All MUSIC-AVQA test errors.} A/V: audio/visual; AV: joint questions. Intervals resample videos.}
\label{tab:avqa-failure-statistics}
\footnotesize
\setlength{\tabcolsep}{3pt}
\begin{tabular}{@{}llrr@{}}
\toprule
Type & Question & Errors / total & Error \% [95\% CI] \\
\midrule
A & Comparative & 214/601 & 35.6 [31.9, 39.4] \\
A & Counting & 160/1022 & 15.7 [13.5, 18.0] \\
AV & Comparative & 384/1115 & 34.4 [31.7, 37.2] \\
AV & Counting & 326/1274 & 25.6 [23.2, 28.0] \\
AV & Existential & 176/995 & 17.7 [15.4, 20.1] \\
AV & Location & 331/927 & 35.7 [32.7, 38.9] \\
AV & Temporal & 274/824 & 33.3 [30.1, 36.4] \\
V & Counting & 247/1199 & 20.6 [18.3, 22.9] \\
V & Location & 228/1228 & 18.6 [16.3, 20.7] \\
\bottomrule
\end{tabular}
\end{table}